\documentclass[10pt,twocolumn,letterpaper]{article}

\usepackage[pagenumbers]{paperstyle}

\usepackage{listings}
\usepackage[T1]{fontenc}
\usepackage{tcolorbox}
\tcbuselibrary{listings,breakable}
\definecolor{promptframe}{HTML}{2B6CB0}
\definecolor{promptback}{HTML}{EEF4FB}
\newtcblisting{promptbox}{listing only, breakable, colback=promptback, colframe=promptframe, boxrule=0.6pt, arc=2mm, left=6pt, right=6pt, top=4pt, bottom=4pt, before skip=6pt, after skip=8pt, listing options={style=prompt}}
\newtcblisting{promptboxfig}{listing only, colback=promptback, colframe=promptframe, boxrule=0.6pt, arc=2mm, left=6pt, right=6pt, top=4pt, bottom=4pt, before skip=6pt, after skip=8pt, listing options={style=prompt}}
\lstdefinestyle{prompt}{
    basicstyle=\rmfamily\normalsize,
    literate={-}{{-}}1,
    breaklines=true,
    breakatwhitespace=true,
    columns=fullflexible,
    keepspaces=true,
    upquote=true,
    showstringspaces=false,
    xleftmargin=0pt,
    breakindent=0pt,
    aboveskip=0pt,
    belowskip=0pt
}

\definecolor{linkblue}{rgb}{0.21,0.49,0.74}
\usepackage[pagebackref,breaklinks,colorlinks,allcolors=linkblue]{hyperref}
\usepackage{placeins}

\providecommand{\SAEarth}{SAEarth\xspace}

\title{SAEarth: Interpreting Earth Embeddings with Sparse Representations and LLM Agents}

\author{
Wenrui Xu$^{1}$ \quad
Gabriel Agostini$^{2}$ \quad
Joshua Blumenstock$^{3,4}$ \quad
Lu Liang$^{1}$ \quad
Emma Pierson$^{5}$ \\[0.4em]
{\normalsize $^{1}$Department of Landscape Architecture and Environmental Planning, University of California, Berkeley} \\
{\normalsize $^{2}$Department of Information Science, Cornell Tech, Cornell University} \\
{\normalsize $^{3}$School of Information, University of California, Berkeley} \\
{\normalsize $^{4}$Goldman School of Public Policy, University of California, Berkeley} \\
{\normalsize $^{5}$Department of Electrical Engineering and Computer Sciences, University of California, Berkeley} \\[0.3em]
{\small Correspondence: \texttt{wenruixu@berkeley.edu}}
}

\AtBeginDocument{\setlength{\parfillskip}{0pt plus 0.65\columnwidth}}
\usepackage{array}
\usepackage{multirow}
\newcolumntype{L}[1]{>{\raggedright\arraybackslash}p{#1}}

\begin{document}
\twocolumn[{\renewcommand\twocolumn[1][]{#1}\maketitle
}]

\begin{abstract}
Earth embeddings encode rich geospatial information, but their dimensions are not interpretable, hampering downstream applications. Here, we translate Earth embeddings into interpretable, sparse representations by (1) training a sparse autoencoder on the embeddings and (2) developing an agentic approach to describe each sparse dimension from satellite imagery (e.g., fields crossed by ``dark, winding hedgerows''). We show, on two widely used Earth embeddings (AlphaEarth and TESSERA), that our sparse representations are both interpretable and information-preserving: our natural-language descriptions accurately describe the sparse dimensions, and the representations largely preserve the information in the original embeddings with only slight decreases in downstream performance. Both steps of our pipeline improve on natural alternatives: sparse representations are more interpretable than the original embeddings or dense representations, and our agentic approach produces more accurate descriptions than alternative approaches. Finally, our sparse representations yield interpretable insights in real-world applications, including wealth prediction and conflict monitoring. We release our representations, interpretations and code at \url{https://github.com/ruaruaxu/saearth}, with an interactive concept explorer at \url{https://saearth.wenruixu.com}.

\end{abstract}

\begin{figure}[t]
    \centering
    \includegraphics[width=\linewidth]{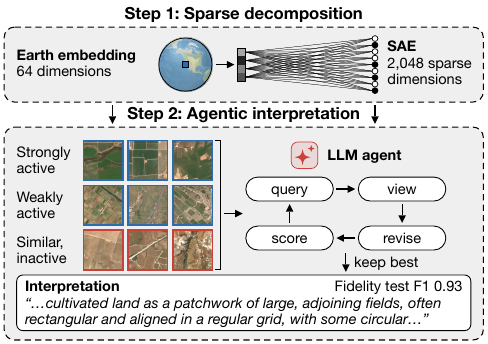}
    \caption{\textbf{\SAEarth (1) decomposes a dense Earth embedding into a sparse representation and (2) describes each dimension in natural language from satellite imagery}, yielding a sparse and interpretable representation. We validate the descriptions on held-out data with both automated and human review.}
    \label{fig:framework}
\end{figure}

\section{Introduction}
\label{sec:introduction}

Earth observation (EO) data from satellite, airborne and ground sensors are invaluable for answering two questions: what a place looks like now (mapping) and how it changes over time (change monitoring). Geospatial foundation models, pretrained on large-scale multimodal EO data, compress satellite imagery, climate, terrain and other information into reusable, location-specific vectors called Earth embeddings \cite{zhuFoundationsEarthClimate2024,rolfEarthEmbeddingsHarnessing2025,stewartEarthEmbeddings2026,tseng2025galileo}, which preserve much of the information in the original data but are much easier to use. Because of this convenience, Earth embeddings from models such as AlphaEarth Foundations (AEF) and TESSERA \cite{brown2025alphaearth,feng2025tessera} have been widely used: models built directly on these embeddings outperform common featurization methods and match purpose-built remote-sensing models in many mapping and monitoring tasks \cite{stewartEarthEmbeddings2026,brown2025alphaearth,maHarvestingAlphaEarthBenchmarking2026}, and they already serve large-scale applications such as geospatial data generation \cite{houriezScalableGeospatialData2025} and poverty mapping \cite{petterssonLeveragingCompactSatellite2025}.

\looseness=-1 While these embeddings are information-rich, a major limitation is their \emph{opacity}: the meaning of each embedding dimension is unknown. This creates two downsides. First, it makes it unclear whether predictions from embeddings can be trusted: users can neither judge whether a prediction relies on sound evidence nor predict in which regions it may fail \cite{aiken2023fairness,hohl2024opening}. Second, it impedes scientific discovery: models trained on the embeddings can predict known labels, but the embeddings cannot by themselves tell scientists what a place looks like nor how it has changed.

\looseness=-1 Recognizing this problem, prior work has sought to interpret the dimensions of Earth embeddings in terms of predefined variables (e.g., known land-cover classes or other environmental variables)~\cite{benavides2026alphaearth,rahmanPhysicallyInterpretableAlphaEarth2026}. These analyses can confirm whether known content is encoded but cannot discover unexpected content in the embeddings, or facilitate scientific discovery by identifying new landscape patterns. Further, these analyses seek to interpret the dimensions of the original dense embedding, but a single dimension may encode multiple concepts that are difficult to capture in a single description~\cite{cunningham2024sparse}. Sparse autoencoders (SAEs) address the latter concern by unpacking dense embeddings into sparse representations~\cite{cunningham2024sparse,gaoScalingEvaluatingSparse2024,movva2025hypothesaes,bussmann2025matryoshka}. Work concurrent with ours has applied SAEs to Earth embeddings~\cite{betti2026earth,benson2026decomposing,young2026earth}, but has again tried to interpret the sparse features by comparing to predefined reference data (such as land-cover maps or event records) or manually reviewing a few features. Reference data alone is unlikely to suffice: Benson et al.~\cite{benson2026decomposing} find that it leaves most features unexplained. No prior work on sparse representations of Earth embeddings thus both 1) accurately explains most sparse dimensions and 2) avoids relying on predefined reference datasets, two properties important for scientific discovery~\cite{movva2026wimhf,movva2025hypothesaes,peng2026position}.

Addressing this need, we provide the first sparse representations of Earth embeddings that have accurate, open-ended natural-language interpretations for each dimension, validated by both automated metrics and human review. To produce these representations, we propose \SAEarth (Figure~\ref{fig:framework}), a two-step pipeline that (1) converts the original embeddings into a sparse representation using an SAE and (2) uses a novel agentic approach to produce an open-ended natural-language interpretation for each dimension from satellite imagery, without reliance on external reference datasets. For example, one dimension in our sparse representation (Figure ~\ref{fig:framework}) is interpreted as ``\emph{a patchwork of large, adjoining fields, often rectangular and aligned in a regular grid}''. We focus on the widely used AlphaEarth embeddings \cite{brown2025alphaearth} for our main analysis, and show similar results on the TESSERA embeddings \cite{feng2025tessera} to demonstrate the robustness of our method. We make the following contributions:

\begin{itemize}
\item \looseness=-1 \textbf{An agentic interpretation method} that describes each sparse dimension in open-ended natural language from satellite imagery, without prespecified reference data. \item \looseness=-1 \textbf{Validation of the interpretations and the representations.} We show that the interpretations accurately describe the sparse dimensions on held-out data, using both human review and automated metrics. We also show that the sparse representations retain most of the information in the original embeddings, allowing accurate reconstruction of the embeddings and yielding only small decreases in performance on downstream predictive tasks. 
\item \looseness=-1 \textbf{Improvements over baselines.} The sparse representations are more interpretable than the original embeddings, or than alternative approaches (e.g., PCA) that produce dense representations. The agentic interpretation approach provides more accurate descriptions of the representation dimensions than do baselines. 
\item \looseness=-1 \textbf{Practical applications on multiple downstream tasks.} On the task of predicting wealth from satellite imagery, a widely studied application~\cite{jeanCombiningSatelliteImagery2016,yeh2020using,zhengSatelliteFoundationModel2026,obadic2024contrastive,ayush2020generating}, we show our sparse representations improve prediction relative to standard controls, and yield interpretable insights into satellite features that predict wealth (e.g., dense urban blocks). To study change monitoring, we use our representations to quantify the impacts of the war in Ukraine, identifying declines in cropland near the front lines of the war. 
\item \looseness=-1 \textbf{Openly released representations, interpretations, and code.} Collectively, these constitute the first sparse Earth embeddings whose dimensions are systematically interpreted in natural language and validated, providing a foundation for future geospatial discovery.
\end{itemize}

\section{Related Work}
\label{sec:related}

\paragraph{Interpreting Earth embeddings.} Earth embeddings are commonly used as black-box features in agriculture, ecology, natural hazard monitoring, forest monitoring and poverty mapping \cite{stewartEarthEmbeddings2026,brown2025alphaearth,maHarvestingAlphaEarthBenchmarking2026,houriezScalableGeospatialData2025,petterssonLeveragingCompactSatellite2025}. Some prior work interprets the original dimensions directly: it compares AlphaEarth dimensions with land cover, elevation and other environmental variables \cite{benavides2026alphaearth,rahmanPhysicallyInterpretableAlphaEarth2026,vanderplas2025neureo}, finds directions for physical surface properties with simulated imagery \cite{she2026pico}, or aligns embeddings with text about locations \cite{tijunaityte2026domain}; unlike our work, it does not produce or interpret sparse representations. 

Closest to our work are three recent papers that first decompose Earth embeddings with SAEs and then interpret a subset of the SAE dimensions using predefined reference data or manual inspection, or score them in terms of monosemanticity metrics. Betti et al.~\cite{betti2026earth} decompose the embeddings of location encoders such as SatCLIP~\cite{klemmer2025satclip} and GeoCLIP~\cite{vivanco2023geoclip}, score the resulting features with monosemanticity metrics, and manually inspect a small number of them. Young and Keshav \cite{young2026earth} show that some SAE features align with predefined reference datasets including event records (e.g., fire records) and land-cover data.  Benson et al.\ \cite{benson2026decomposing} score SAE representations on reconstruction performance, monosemanticity, and other metrics, and attempt to align them against predefined reference concepts, finding that most SAE features align with no concepts and highlighting the need to go beyond reference concepts to explain SAE dimensions.
\SAEarth differs from all three of these works in several ways: (1) it interprets each sparse dimension directly from satellite imagery, allowing identification of new landscape patterns beyond predefined concepts; (2) it seeks to interpret all dimensions of the SAE (except a very small minority that activate extremely rarely); and (3) it systematically validates these interpretations using both automated metrics and human review. Overall, then, \SAEarth produces the first sparse earth embeddings where \emph{all} dimensions have validated natural-language explanations directly from satellite imagery.

\paragraph{SAEs.} SAEs decompose model representations into sparse representations that have been shown to be more interpretable in some contexts~\cite{bricken2023monosemanticity,templeton2024scaling}. They have been applied to interpret language, vision and protein model representations \cite{cunningham2024sparse,pach2025monosemantic,simonInterPLMDiscoveringInterpretable2025,zaigrajew2025hierarchical,stevens2025interpretable,rao2024discover} and to generate testable hypotheses from text data \cite{movva2025hypothesaes,movva2026wimhf,wang2026your,peng2026position,dai2026three}. We build on TopK, BatchTopK and Matryoshka SAEs \cite{gaoScalingEvaluatingSparse2024,bussmann2024batchtopk,bussmann2025matryoshka}. 

\paragraph{Automated interpretability.} \looseness=-1 To explain dimensions of a representation automatically, early methods match a unit's activation regions against human-labeled segmentation masks and choose from fixed categories \cite{bau2017network}. Later methods generate open-vocabulary descriptions directly \cite{hernandez2022milan,oikarinen2023clipdissect,kalibhat2023falcon} or have LLMs write explanations \cite{bills2023language}, scaling to millions of SAE features of LLMs \cite{paulo2025automatically}, and multimodal agents design experiments to test their explanations \cite{shaham2024maia}. These explanations need rigorous evaluation: dedicated tests find them often wrong or incomplete \cite{huang2023rigorously,kopf2024cosy,schwettmann2023find}, and scores of how well an explanation predicts activations can be similar on randomly initialized and trained models \cite{heap2025automated}. \SAEarth builds on this work by developing an automated interpretability approach that works on Earth observation data specifically, and rigorously validating the method using both automated metrics and human review.

\section{Method}
\label{sec:method}

\looseness=-1 \SAEarth turns Earth embeddings into interpretable concepts in two steps (Figure~\ref{fig:framework}). First, it decomposes the embedding into a sparse representation using an SAE (\S\ref{sec:sae}), and second, it uses an agent to produce a natural-language interpretation of each dimension in terms of satellite imagery \cite{movva2025hypothesaes,movva2026wimhf} (\S\ref{sec:interpretation}). We refer to a dimension together with its interpretation as a \emph{concept}.

\subsection{Sparse Decomposition}
\label{sec:sae}

SAEs use a linear encoder to map an input to a sparse latent vector and a linear decoder to reconstruct the input from it, producing a sparse representation that is trained to preserve the information in the input \cite{cunningham2024sparse,gaoScalingEvaluatingSparse2024}. Let $\mathbf{x}_i \in \mathbb{R}^D$ be the Earth embedding of location-year $i$ ($D = 64$ for AlphaEarth). The SAE encodes $\mathbf{x}_i$ as
\begin{align}
\mathbf{z}_i &= \mathrm{ReLU}\big(\mathrm{TopK}(\mathbf{W}_{\mathrm{enc}}(\mathbf{x}_i - \mathbf{b}_{\mathrm{pre}}) + \mathbf{b}_{\mathrm{enc}})\big), \label{eq:encoder}\end{align}
and reconstructs it as
\begin{align}
\hat{\mathbf{x}}_i &= \mathbf{W}_{\mathrm{dec}}\,\mathbf{z}_i + \mathbf{b}_{\mathrm{pre}}, \label{eq:decoder}
\end{align}
where $\mathbf{W}_{\mathrm{enc}} \in \mathbb{R}^{M\times D}$, $\mathbf{b}_{\mathrm{enc}} \in \mathbb{R}^{M}$ and $\mathbf{W}_{\mathrm{dec}} \in \mathbb{R}^{D\times M}$, and $\mathbf{b}_{\mathrm{pre}} \in \mathbb{R}^{D}$ is subtracted before encoding and added back after decoding \cite{gaoScalingEvaluatingSparse2024,movva2025hypothesaes}. TopK leaves the $K$ largest activations unchanged and sets the rest to zero. Each entry of $\mathbf{z}_i$ is one dimension of the sparse representation: $M$, the dictionary size, is the dimensionality of $\mathbf{z}_i$, and $K$ is the number of dimensions allowed to be nonzero per input. 

To train the SAE, we use the Matryoshka SAE loss \cite{bussmann2025matryoshka}, which encourages the representation to learn both coarse and fine features: nested prefixes of the first 128, 384, 896 and 2,048 dimensions must each reconstruct the embedding \cite{pach2025monosemantic}, and we call the dimensions that each prefix adds levels L1--L4, with L1 corresponding to the most coarse and common features and L4 corresponding to the most rare and granular ones  (Supplementary Sec.~\ref{app:method}).

\looseness=-1 We use $M = 2{,}048$ and $K = 4$, chosen from 45 $(M, K)$ combinations using the train and validation datasets alone, because it best balances reconstruction quality, interpretation fidelity and the share of dimensions that can be interpreted (Supplementary Sec.~\ref{app:method}).

\looseness=-1 \SAEarth uses an SAE by default, but our framework extends flexibly to other sparse decompositions. Below, we also show that our framework works well with k-means \cite{lloyd1982least,arthur2007kmeans}, which assigns each location-year to a single cluster (i.e., provides a sparse one-hot representation for each location-year) with $M$ = 2,048 clusters.

\subsection{Agentic Interpretation}
\label{sec:interpretation}

The goal of this step is to generate a natural-language interpretation of each dimension of the sparse representation: i.e., a description of the landscape features that appear in the satellite imagery when that dimension activates. To generate these descriptions, we use an agent (GPT-6 Luna) that is given access only to satellite images (i.e., annual Sentinel-2 RGB composites, 1.28 km across, 10m resolution) and the corresponding activations of the SAE dimension, with no location information.

We want the agent to produce interpretations with high \emph{fidelity}, meaning that they accurately predict when the SAE dimension activates. To measure fidelity, we follow a standard procedure from past work~\cite{movva2025hypothesaes}: a separate LLM annotator (also GPT-6 Luna) annotates, for each satellite image in a set, whether the image matches the interpretation. Each set contains only images in the top third of the SAE dimension's nonzero activations, labeled 1, and images where the dimension is zero, labeled 0. Fidelity is the F1 score of the annotations against these labels. Importantly, the LLM annotator is never given access to the SAE dimension, so it cannot ``cheat'' on this task and inflate the F1 score; its annotations are based on images alone. 

To allow the agent to interpret each dimension and to evaluate the fidelity of its interpretations, we create three disjoint datasets for each dimension: 

\begin{itemize}
\item Discovery set. This set holds all location-years outside the validation and test locations (about 8.4 million images). The agent can freely sample and view images from this set, up to 50 at a time, and uses them to produce candidate interpretations and revise them.
\item Fidelity validation set. This set has 50 positives (locations in the top third of the SAE dimension's nonzero activations) and 50 negatives (zero-activation locations). The agent can ask the annotator to score a candidate interpretation on this set, but cannot see its images. 
\item Fidelity test set. This set has another 50 positives and 50 negatives, drawn the same way. The agent never sees it; the annotator labels it once for the final fidelity.
\end{itemize}

\looseness=-1 To prevent data leakage, no location appears in more than one of these sets. We interpret only dimensions whose top third of nonzero activations contains at least 150 distinct locations, which is enough to form the three sets. This allows us to generate interpretations for the large majority of SAE dimensions (1,790/2,048 = 87\%), which account for more than 99\% of activations. 

\looseness=-1 To generate its interpretations, the agent cycles through querying the discovery set, viewing the images, revising its candidate interpretation and scoring it on the fidelity validation set. When querying, it can sample from a range of activation quantiles, random zero-activation samples, or zero-activation samples closest in embedding space to strongly activating ones. A new candidate replaces the current best only if its validation F1 is strictly higher, and the run stops when the F1 reaches 1, fails to improve three times in a row, or when the agent reaches its budget of 10 scoring calls or 50 total actions. We provide further details in Supplementary Sec.~\ref{app:method}.

\section{Experimental Setup}
\label{sec:setup}

\subsection{Datasets}
\label{sec:data}

\paragraph{Earth embeddings.} Our main experiments use AlphaEarth \cite{brown2025alphaearth}, 64-dimensional annual embeddings at 10~m resolution learned from multi-source observations including Sentinel-2, Sentinel-1 and Landsat. We use its publicly released Supplemental Training Coordinates, with embeddings at 4,812,396 locations and 8,412,363 location-years (2017--2023), split by location into train, validation and test; we use the train set to train the SAE, the validation set to choose its hyperparameters, and the test set to compute its reconstruction performance (Supplementary Sec.~\ref{app:data}). The Supplemental Training Coordinates are the locations actually used to train AlphaEarth, and cover diverse ecoregions and habitats \cite{brown2025alphaearth}. To ensure our method is robust, we also report the results of our method on the TESSERA embeddings \cite{feng2025tessera} (128-dimensional annual embeddings at 10~m resolution, learned self-supervised from Sentinel-1 and Sentinel-2 time series) in Supplementary Sec.~\ref{app:tessera}.

\looseness=-1 We evaluate whether our sparse representations perform well on the following datasets used for standard downstream geospatial tasks. We describe two in detail here and provide more details on the other three in the supplement. 

\paragraph{Mapping: Wealth prediction.} Wealth prediction from satellite imagery is a widely studied task~\cite{jeanCombiningSatelliteImagery2016,yeh2020using,zhengSatelliteFoundationModel2026,obadic2024contrastive,ayush2020generating}; we assess how well the sparse representations can predict wealth. Following prior work, we predict the household wealth of each Demographic and Health Surveys (DHS)~\cite{icf2024dhs} cluster (a village or urban neighborhood), as measured by its asset wealth index. The samples are 17,389 clusters from 33 surveys in 30 countries in 2017--2024, split by country into five folds \cite{yeh2020using}. We predict wealth from the representation in two steps. A Lasso first selects the dimensions relevant to wealth, and XGBoost then predicts wealth from them. We fit both steps on four folds and test on the remaining fold, repeating this for each of the five folds. We report the squared Pearson correlation ($r^2$) between predicted and true wealth over all clusters, with 95\% confidence intervals from a bootstrap over countries. We assess whether representations improve predictive performance beyond a set of standard control variables: VIIRS nightlights \cite{elvidge2021viirs}, WorldPop population density \cite{bondarenko2025worldpop} and urban or rural status. We also compare the predictive power of the sparse representations with the baselines in \S\ref{sec:baselines}. Supplementary Sec.~\ref{app:downstream} provides further details. 

\paragraph{Change monitoring: Impacts of the war in Ukraine.} Prior work has used satellite imagery to study the impact of the war in Ukraine~\cite{skakun2019satellite,chen2024ukraine,zhang2025abandoned}. Here, we use our sparse representations to provide insight into these impacts: specifically, we identify SAE concepts that have changed the most at the front lines of the war, relative to in control locations further away. We compare locations within 10~km of the 2023--2024 front line, taken from the daily maps of the Institute for the Study of War \cite{isw2026ukrainemap}, to a ``control group'' that lies 50--100~km from it (Supplementary Sec.~\ref{app:downstream}); in total, our dataset consists of 16,661 locations on a 1,280~m grid, and for each location we use representations for each year from 2017 to 2025. We do not compare to baselines on this task, because there is no clear predictive performance metric.

\paragraph{Other tasks.} We use three additional tasks to compare the predictive performance of the sparse representations to that of the baselines discussed in \S\ref{sec:baselines}. Global land-cover classification (GLanCE \cite{brown2025alphaearth,stanimirova2023glance}) predicts land-cover class from the representation, using test balanced accuracy as the prediction metric. Canadian crop-type classification \cite{brown2025alphaearth,aafc2021groundtruth} predicts crop type from the representation, using test balanced accuracy as the prediction metric. Forest-loss detection is a binary prediction task, separating 8,440 points where the Global Forest Change dataset \cite{hansen2013forest} records forest loss in 2021--2024 against 321,290 points that stay forested. Supplementary Sec.~\ref{app:downstream} provides additional details on these tasks.

\subsection{Metrics}
\label{sec:criteria}

We want our sparse representations to fulfill two key desiderata. First, they must be \emph{interpretable}: the individual dimensions of the representation must be accurately captured by their natural-language interpretations. Second, they must \emph{retain the information} in the original dense Earth embeddings. We assess both these desiderata using the metrics below.

\paragraph{Interpretability Metric 1: Fidelity.} \looseness=-1 \label{sec:fidelity}Fidelity measures whether an interpretation accurately predicts, from the satellite imagery alone, when the corresponding SAE dimension activates~\cite{movva2025hypothesaes,movva2026wimhf}. As described in \S\ref{sec:interpretation}, we use a held-out set of locations to compute fidelity, defining fidelity as the F1 score between two binary vectors: the true activation labels (whether the dimension activates on each image) and the annotator’s predictions (whether the annotator, given only the interpretation, decides each image matches it). An F1 of 1 means that the interpretation separates the two groups perfectly, and an annotator answering at random would score 0.5. In addition to these automated metrics, we also conduct human review: two human annotators independently evaluate the interpretations of 100 randomly drawn SAE dimensions. For each dimension they assess whether the LLM annotator accurately annotates the images, and whether the agent-generated interpretation matches the most strongly activating images (further details in Supplementary Sec.~\ref{app:evaluation}).

\paragraph{Interpretability Metric 2: Faithfulness.} We call an interpretation \emph{faithful} when its fidelity (i.e., F1 score) is at least 0.69, the F1 threshold above which most human evaluations say they ``agree'' with an interpretation (Supplementary Sec.~\ref{app:evaluation}). We report the percentage of dimensions with faithful interpretations.

\label{sec:utility}

\begin{figure*}[t]
    \centering
    \includegraphics[width=\linewidth]{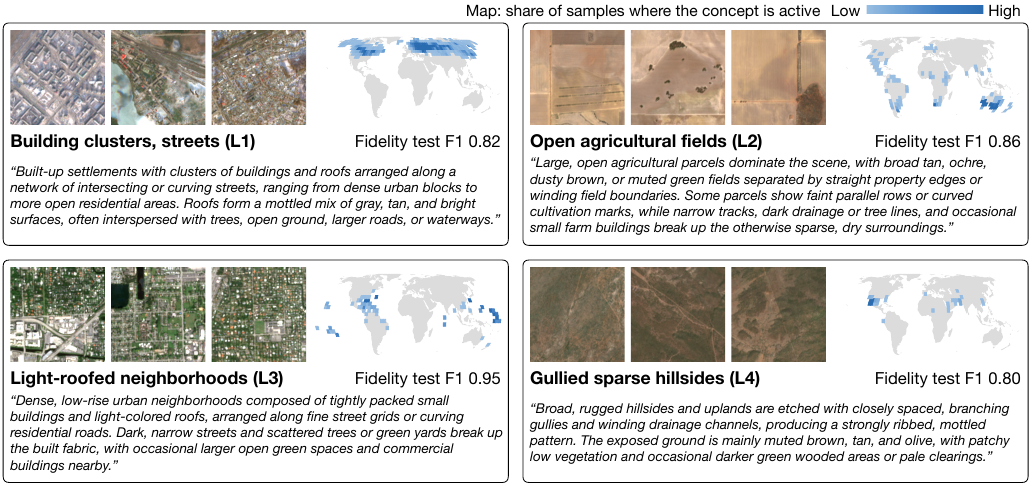}
    \caption{\textbf{\SAEarth dimensions activate on coherent clusters of satellite images that are accurately described by their interpretations.} Four randomly chosen SAE dimensions, one per Matryoshka level from coarse (L1) to fine-grained (L4), each with its most strongly activating images, short name, interpretation, fidelity, and a map of the share of location-years in each 5$^\circ$ cell where the concept is active.}
    \label{fig:gallery}
\end{figure*}

\paragraph{Information Retention Metric 1: Reconstruction.} This metric measures how accurately the original embedding can be reconstructed from the sparse representation. Using test locations not used to fit sparse representations, we compute:
\begin{equation}
R^2 = 1 - \frac{\sum_i \|\mathbf{x}_i - \hat{\mathbf{x}}_i\|_2^2}{\sum_i \|\mathbf{x}_i - \bar{\mathbf{x}}\|_2^2},
\label{eq:r2}
\end{equation}
\looseness=-1 where $\hat{\mathbf{x}}_i$ is the embedding reconstructed from the decomposition and $\bar{\mathbf{x}}$ is the mean embedding. 

\paragraph{Information Retention Metric 2: Downstream Utility.} This metric measures predictive performance on the four labeled downstream tasks in \S\ref{sec:data}: wealth prediction, land-cover classification, crop-type classification, and forest-loss detection. For each task, we compare the predictive power of the sparse representations with that of the original dense embeddings and the baselines in \S\ref{sec:baselines}.

\subsection{Baselines and Ablations}
\label{sec:baselines}

\looseness=-1 \SAEarth has two steps --- generating a sparse representation (\S\ref{sec:sae}) and interpreting its dimensions (\S\ref{sec:interpretation}). For both steps, we compare to alternative methods. 

\paragraph{Step 1: Generating the representation.} \looseness=-1 Our method generates a sparse representation using an SAE (with k-means as an alternative option). To evaluate whether sparsity indeed improves interpretability while retaining information, we compare to six alternative methods that generate dense representations that are used in prior work \cite{cunningham2024sparse, benson2026decomposing}. First, the \emph{raw dimensions} baseline~\cite{cunningham2024sparse} simply uses the original 64 dimensions of the AlphaEarth embedding. Second, the \emph{random directions} baseline~\cite{cunningham2024sparse} projects the embedding onto random unit vectors. We report results using both 64 random vectors (to match the dimensionality of the embedding) and 2,048 (to match the dictionary size of the SAE) (Supplementary Sec.~\ref{app:evaluation}). We additionally evaluate three common linear decomposition methods, all with 64 dimensions (the maximum number permitted by the original embedding): PCA \cite{pearson1901lines}, independent component analysis (ICA) \cite{hyvarinen2000independent} and non-negative matrix factorization (NMF) \cite{lee1999nmf}. To ensure a fair comparison to all six representation generation baselines, we alter only the representation generation step and otherwise keep the pipeline, including the agentic interpretation component, the same (Supplementary Sec.~\ref{app:evaluation}).

\paragraph{Step 2: Agentic interpretation.} We compare our full agentic pipeline with four alternative methods for generating interpretations: three ablations of the agent, and one common non-agentic baseline. The \emph{No feedback} ablation samples and views images as usual and produces as many candidate interpretations as the full agent, but does not receive feedback on its interpretations (i.e., fidelity scores on the validation set). The \emph{No sample choice} ablation keeps validation feedback but cannot query on its own. Instead, it views a fixed set of images drawn in advance, as many as the full agent viewed, half of them activating images spread evenly across activation levels and half zero-activation images. The \emph{No feedback or choice} ablation removes both. Finally, \emph{Top-k one-shot}, a common non-agentic baseline~\cite{bills2023language,paulo2025automatically}, views only the 50 most strongly activating images and produces a single interpretation in one pass, with no iteration (Supplementary Sec.~\ref{app:evaluation}).

\section{Results}
\label{sec:results}

\subsection{\SAEarth Generates Interpretable Representations}
\label{sec:encodes}

\looseness=-1 The agent's natural-language interpretations accurately describe the sparse representations that \SAEarth produces. Specifically, fidelity is high: the 1,790 interpretations reach a median test F1 of 0.84. 96.4\% of interpretations (1,726/1,790) are faithful --- i.e., have an F1 of at least 0.69, the F1 threshold above which most human evaluations say they ``agree'' with an interpretation (\S\ref{sec:criteria}). Figure~\ref{fig:gallery} shows four randomly drawn concepts (one from each of the four Matryoshka levels of granularity; \S\ref{sec:sae}), illustrating that the most strongly activating images share clear common features that match their interpretations. Our method also achieves high fidelities on a second embedding, TESSERA: the 1,719 concepts reach a median test F1 of 0.82 (Supplementary Sec.~\ref{app:tessera}).

\looseness=-1 Human evaluation (\S\ref{sec:fidelity}) corroborates the quality of the agentic interpretations and LLM annotations. The two human annotators give the interpretations an average score of 4.21 on a 1--5 scale (where 5 indicates that they ``strongly agree'' with the interpretation, and 4 that they ``agree''); 84\% of their ratings are a 4 or 5. Human evaluators also validate the LLM annotations: replacing the LLM annotator (which assesses whether each image matches the agentic interpretation) with human annotators yields F1 scores of 0.82 and 0.80, comparable to the 0.81 of the LLM annotator on the same images. Human annotators also agree with the LLM annotator on a per-image level (Cohen's $\kappa$ of 0.68 and 0.67, indicating ``substantial agreement''~\cite{landis1977measurement}, and supporting the reliability of the annotations) and with each other ($\kappa$ of 0.70). Collectively, these validations support using LLMs to interpret and annotate the images.

\looseness=-1 As Figure~\ref{fig:gallery} illustrates, the interpretations also provide more granular detail than do prespecified land-cover categories, showing the benefit of open-ended natural-language descriptions. In particular, compared with simply predicting each sparse dimension from the WorldCover class \cite{zanaga2022worldcover} most common among its activating locations, the SAE interpretations achieve a mean F1 gain of 0.09, and this gain in granularity is largest where no single land-cover class describes the landscape: it reaches 0.27 for the 374 dimensions whose most common class covers at most half of their activating locations (Supplementary Sec.~\ref{app:evaluation}).

\looseness=-1 These faithful interpretations allow us to describe what an embedding encodes; we provide some brief examples here and a detailed analysis in Supplementary Sec.~\ref{app:encodes}. In AlphaEarth, the four largest concepts by activation mass are ``Subtropical dry scrub'', ``Tropical forest canopy'', ``Rugged mountain terrain'' and ``Boreal forest and tundra'' (we describe these concepts succinctly here for space, but the full dimension description is more detailed). We group concepts into higher-level \emph{themes} by clustering the sentence embeddings of their interpretations (Supplementary Sec.~\ref{app:encodes}), defining the activation of a theme as the sum of the activations of its concepts. ``Arid drylands'' and ``Forests and clearings'' are the themes with the largest shares in AlphaEarth (30.2\% and 20.5\%), consistent with drylands and forests covering large parts of Earth's land surface~\cite{pravalie2016drylands,fao2020fra}. 

\subsection{Sparse Representations Improve Interpretability Relative to Dense Representations While Retaining Information}
\label{sec:results-criteria}

\looseness=-1 The sparse representations generated by \SAEarth are more interpretable than the dense representations of the six baselines (Table~\ref{tab:criteria}). Specifically, the median fidelity for the sparse representations generated by the SAE is 0.84, as opposed to 0.76 for the best baseline, a statistically significant increase ($p < 10^{-9}$; Supplementary Sec.~\ref{app:evaluation}). Notably, none of the baselines improves fidelity relative to simply using random directions.

\begin{table}[t]
\centering\footnotesize
\caption{\textbf{Sparse \SAEarth representations (top two rows) are more interpretable than dense baselines (bottom rows) and allow accurate reconstruction of the original embeddings.} There are two interpretability metrics: ``fidelity'' reports the median test F1; ``faithful'' reports the percentage of dimensions with test F1 $\geq 0.69$ (the threshold at which most human annotators agree with an interpretation). The final column reports the $R^2$ for reconstructing the original embedding; dense baselines use the 4 dimensions that reconstruct each location best.}
\label{tab:criteria}
\setlength{\tabcolsep}{3pt}
\begin{tabular}{@{}llccc@{}}
\toprule
 & Method & Fidelity & Faithful & Reconstruction\\
\midrule
\multirow{2}{*}{\emph{\SAEarth}} & SAE & \underline{0.84} & \underline{96\%} & \textbf{0.87}\\
 & k-means & \textbf{0.86} & \textbf{98\%} & \underline{0.81}\\
\midrule
\multirow{5}{*}{\emph{Baselines}} & Raw dimensions & 0.75 & 64\% & 0.31\\
 & Random directions & 0.76 & 78\% & 0.30\\
 & PCA & 0.74 & 61\% & 0.50\\
 & ICA & 0.76 & 69\% & 0.75\\
 & NMF & 0.66 & 42\% & 0.41\\
\bottomrule
\end{tabular}
\end{table}
 
\begin{figure}[t]
    \centering
    \includegraphics[width=\linewidth]{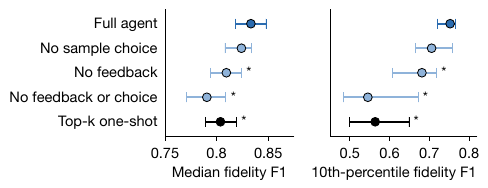}
    \caption{\textbf{The full agentic pipeline (top) improves interpretations relative to alternative methods (bottom).} We report the median (left) and 10th percentile (right) of test F1 across the 100 dimensions for each method; the latter improves particularly dramatically. Error bars are 95\% bootstrap CIs, and $*$ marks methods that differ statistically significantly from the full agent.}
    \label{fig:fidelity}
\end{figure}

\looseness=-1 The sparse representations also retain the information in the original embeddings. With only four active dimensions per location, the SAE representation reconstructs the embedding with a high $R^2$ of 0.87. In contrast, for the dense representation baselines, choosing 4 dimensions for each location that optimized for reconstruction $R^2$ yields an $R^2$ of only 0.30--0.75 ($p < 0.001$; Supplementary Sec.~\ref{app:evaluation}). These results indicate that the sparse representations more effectively compress the original embeddings into a small number of dimensions. 

\looseness=-1 Results are similar on TESSERA: the SAE representations achieve a median fidelity of 0.82, compared with at most 0.71 for the dense representations, and the SAE again reconstructs the embedding best ($R^2$ of 0.73, compared with at most 0.64; Supplementary Sec.~\ref{app:evaluation}).

\looseness=-1 As discussed in \S\ref{sec:sae}, we compare two methods for generating sparse representations --- SAEs and k-means --- since our framework flexibly accommodates either. We find that the SAE achieves a higher reconstruction $R^2$ and a slightly lower fidelity. We also find that the SAE outperforms k-means on the downstream tasks we consider (Supplementary Sec.~\ref{app:downstream}). We thus use the SAE for our experiments below, but retain k-means as a hyperparameter option that may be used in future applications of our method.

\begin{table}[t]
\centering\footnotesize
\caption{\textbf{The SAE representation retains most of the embedding's predictive performance on four downstream tasks.}}
\label{tab:downstream}
\setlength{\tabcolsep}{3pt}
\begin{tabular}{@{}lcccc@{}}
\toprule
 & Wealth & Land cover & Crop type & Forest loss\\
Input & $r^2$ & Bal.\ acc. & Bal.\ acc. & AUC\\
\midrule
SAE representation & 0.69 & 0.64 & 0.58 & 0.93\\
AEF-64 (full embedding) & 0.69 & 0.69 & 0.63 & 0.96\\
\bottomrule
\end{tabular}
\end{table}

\subsection{The Agentic Pipeline Improves Interpretations}
\label{sec:ablation}

\looseness=-1 We evaluate whether our full agentic interpretation pipeline (\S\ref{sec:interpretation}) improves the quality of the interpretations relative to the four alternative methods described in \S\ref{sec:baselines} and find that it does (Figure~\ref{fig:fidelity}). We test how well the methods interpret 100 dimensions (25 per Matryoshka level, drawn at random). Our full agentic pipeline improves fidelity relative to all four alternatives, with statistically significant improvements relative to three of them (Supplementary Sec.~\ref{app:evaluation}). Held-out validation feedback contributes more to the agent's performance than choosing which samples to inspect. Relative to the common Top-k one-shot approach, the full agentic pipeline helps most when interpreting the dimensions is challenging: the 10th percentile of fidelity rises from 0.56 to 0.75 ($+0.19$, $p < 0.002$; Figure~\ref{fig:fidelity}, right), considerably more than the improvement in median fidelity.

\subsection{Learned Sparse Concepts Yield Insights on Downstream Tasks}
\label{sec:downstream}

\looseness=-1 Here, we evaluate the performance of the sparse representations on the downstream tasks described in \S\ref{sec:data}. We first compare the predictive performance of the sparse representations to that of the raw embeddings. Because the major benefit of the sparse representations is their interpretability, we then evaluate the interpretable insights they yield; for space, we focus on two of the downstream tasks, and provide further details for the others in Supplementary Sec.~\ref{app:downstream}. 

\paragraph{Predictive performance relative to the original embeddings.} \looseness=-1 Across the four labeled tasks, the sparse representations perform about as well as the full embedding (Table~\ref{tab:downstream}; Supplementary Sec.~\ref{app:downstream} compares all decompositions). Measured as the gain over chance performance, the sparse representations retain 99.6\% of the full embedding's performance in wealth prediction, 91\% in both land-cover and crop-type classification, and 94\% in forest-loss detection. The small drop is expected, because a sparse representation reconstructs the embedding well but not perfectly ($R^2 = 0.87$ for the SAE). Collectively, these results show that the sparse representations improve interpretability without sacrificing much predictive power. 

\begin{figure}[t]
    \centering
    \includegraphics[width=\linewidth]{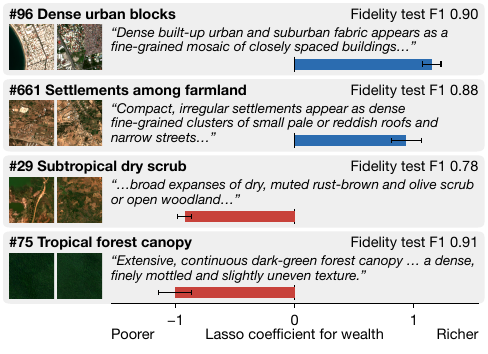}
    \caption{\textbf{\SAEarth concepts reveal which landscapes predict wealth.} We show the two concepts with the most positive (blue) and most negative (red) Lasso coefficients, with their two most strongly activating images and interpretation excerpts. Bars show the mean coefficient over the five cross-validation folds, and whiskers show $\pm$1 standard error across folds.}
    \label{fig:dhs}
\end{figure}

\begin{figure}[t]
    \centering
    \includegraphics[width=\linewidth]{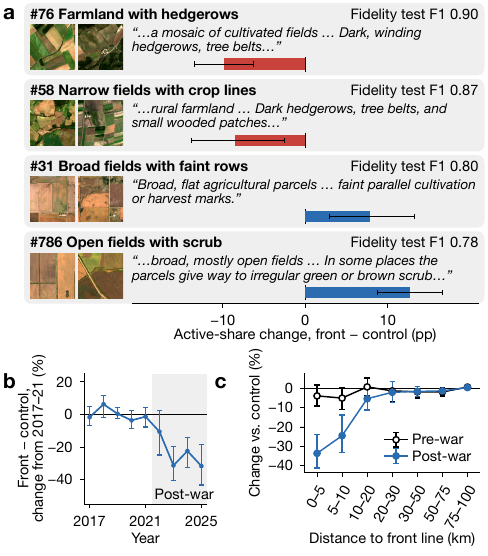}
    \caption{\textbf{\SAEarth concepts interpretably describe the impacts of the war in Ukraine.} \textbf{(a)} Concepts whose active share (the share of locations where the concept is active) declined (red) or rose (blue) the most, front line relative to control. \textbf{(b)} Summed activation of the ``Agricultural fields'' theme over time, front line relative to control. \textbf{(c)} Change by distance to the front line, relative to control (pre-war: 2020--21 vs.\ 2017--19; post-war: 2023--25 vs.\ 2017--21). Error bars plot 95\% confidence intervals.}
    \label{fig:ukraine}
\end{figure}

\paragraph{Wealth prediction.} \looseness=-1 Adding the sparse representations to the standard controls used in past work (nightlights, population density and urban or rural status~\cite{aiken2023fairness,jeanCombiningSatelliteImagery2016,yeh2020using,chi2022microestimates}) improves predictive power, increasing the pooled $r^2$ of a nonlinear predictor (XGBoost~\cite{chen2016xgboost}) from 0.594 to 0.688 ($+0.094$, 95\% CI [$-0.012$, 0.215]), about the same as adding the full AlphaEarth embedding (0.691). Figure~\ref{fig:dhs} plots the concepts that most strongly predict wealth. In general, concepts that signal higher population density positively predict wealth. Past work has also specifically searched for and identified this trend~\cite{aiken2023fairness}, but our concepts identify it without any \text{a priori} focus on population density. Concepts that signal especially high population density are especially predictive (e.g., ``Dense urban blocks'' has a larger coefficient than ``Settlements among farmland''). 

\paragraph{Impacts of the war in Ukraine.} \looseness=-1 Overall, the ``Agricultural fields'' theme --- i.e., the 274 concepts whose interpretations describe farmland (\S\ref{sec:encodes}) --- falls by 28\% after the war begins, comparing the front line to control locations further away (Figure~\ref{fig:ukraine}b). This finding, which we identify from the concepts alone without any prior hypotheses, dovetails with past work that studied cropland specifically~\cite{skakun2019satellite,chen2024ukraine,zhang2025abandoned}. 

\looseness=-1 The individual \SAEarth concepts add nuance to this result: strikingly, among all 1,790 concepts, the concepts that increase the most in prevalence \emph{and} the concepts that decrease the most in prevalence are both farmland-related (Figure~\ref{fig:ukraine}a). Concepts capturing structured, actively cultivated fields (``Farmland with hedgerows'' and ``Narrow fields with crop lines'') decrease, while concepts capturing broad fields with faint rows or scrub increase. This shift is consistent with fields being left uncultivated after they are abandoned due to conflict, adding granular detail to the finding of an overall decrease in farmland.

\looseness=-1 The sparse concepts also show which areas are most impacted by the war: declines in farmland are largest near the front line ($-34\%$ within 5~km and $-25\%$ at 5--10~km relative to control locations, compared to $-2\%$ to $+0.4\%$ beyond 20~km; Figure~\ref{fig:ukraine}c). Overall, these results show that sparse concepts can interpretably describe the impacts of the war in Ukraine and which regions were most affected.

\section{Conclusion}
\label{sec:conclusion}

\looseness=-1 We present \SAEarth, a method for producing the first sparse representations of Earth embeddings with accurate natural-language interpretations for each dimension, validated by both automated metrics and human review. Across two embedding datasets (AlphaEarth and TESSERA), we show that our sparse representations largely preserve the information in the original dense Earth embeddings and perform well on downstream tasks while greatly improving interpretability. We release our representations and interpretations as a resource for the geospatial community, and hope they will serve as a foundation for future work to accelerate scientific discovery from geospatial data.

\renewcommand{\topfraction}{0.9}
\renewcommand{\dbltopfraction}{0.9}
\renewcommand{\textfraction}{0.07}
\renewcommand{\floatpagefraction}{0.5}
\renewcommand{\dblfloatpagefraction}{0.5}
\setcounter{topnumber}{3}
\setcounter{dbltopnumber}{3}
\setcounter{totalnumber}{5}
\setcounter{figure}{0}
\setcounter{table}{0}
\renewcommand{\thefigure}{S\arabic{figure}}
\renewcommand{\thetable}{S\arabic{table}}
\let\maketitle\relax
\renewcommand{\bibliographystyle}[1]{}
\renewcommand{\bibliography}[1]{}
\maketitlesupplementary
\appendix

\section{Dataset Details}
\label{app:data}

\subsection{Earth Embeddings}
\label{app:data-embeddings}

We analyze two Earth embeddings, AlphaEarth and TESSERA. Both use the same sample locations, the Supplemental Training Coordinates that AlphaEarth releases publicly, for three reasons. First, they are the locations that AlphaEarth actually used in training. They are drawn mainly by stratified sampling over the 846 RESOLVE ecoregions worldwide and supplemented with locations dense in geographic text and with nearshore ecosystems such as coral reefs and intertidal zones, so they cover all kinds of ecoregions and habitats and are representative \cite{brown2025alphaearth}. Second, the coordinates are publicly released, so the sample can be reproduced in full. Third, TESSERA has not released its training samples, and sharing these locations keeps the comparison of the two embeddings free of sample differences. The sample contains 8,412,363 location-years at 4,812,396 locations, split by location into 6,729,802 train, 841,295 validation and 841,266 test location-years, so all location-years of a location fall in the same split.

\paragraph{AlphaEarth.} AlphaEarth Foundations \cite{brown2025alphaearth} provides 64-dimensional annual embeddings at 10~m resolution, learned from multi-source observations including Sentinel-2, Sentinel-1 and Landsat. Each official training record gives a coordinate and a support period, and most locations have two records with different periods, so a location can correspond to two location-years. We map the support period to the year with the most overlapping days (2017--2023) and take the 64-dimensional vector of the native 10~m pixel that contains the coordinate.

\paragraph{TESSERA.} TESSERA \cite{feng2025tessera} provides 128-dimensional annual embeddings at 10~m resolution, learned self-supervised from Sentinel-1 and Sentinel-2 time series. We extract the TESSERA v1.1 embedding at the same location and year. TESSERA embeddings exist for 98.3\% of the 8,412,363 location-years, and we analyze only these.

\subsection{Satellite Imagery}
\label{app:data-rgb}

The RGB images are annual Sentinel-2 surface-reflectance composites (bands B4, B3 and B2) over a 1.28~km square at 10~m resolution. Each composite is the median of up to 12 scenes, the three least cloudy scenes of each quarter. Interpretation and fidelity evaluation use only the images whose pixels are all valid, 8,400,765 location-years (99.86\%). SAE training and encoding do not need images and therefore use all embeddings.

\section{Method Details}
\label{app:method}

\subsection{Sparse Decomposition: SAE Training and Selection}
\label{app:selection}

\paragraph{SAE training.} The SAE has two training objectives: the reconstruction loss requires the SAE to reconstruct the input embedding, and the auxiliary loss keeps dimensions from staying unused. The other training settings follow Pach et al.\ \cite{pach2025monosemantic}, with batch size 4,096 and 100,000 Adam steps.

We use a Matryoshka SAE, which requires nested prefixes of the dictionary to reconstruct the input on their own as well, so the earliest dimensions learn more general concepts \cite{bussmann2025matryoshka}. The four prefixes are the first 1/16, 3/16 and 7/16 of the dictionary and the full dictionary, that is, $\mathcal{P} = \{128, 384, 896, 2{,}048\}$ \cite{pach2025monosemantic}. With $\hat{\mathbf{x}}_i^{(m)}$ the reconstruction from the first $m$ dimensions only, the reconstruction loss averages the errors of the four prefixes ($B$ is the number of samples in a batch, and the superscript $(:m)$ keeps only the first $m$ dimensions):
\begin{equation*}
\begin{aligned}
\mathcal{L}_{\mathrm{rec}} &= \frac{1}{|\mathcal{P}|}\sum_{m \in \mathcal{P}} \frac{1}{B}\sum_{i=1}^{B} \big\lVert \mathbf{x}_i - \hat{\mathbf{x}}_i^{(m)} \big\rVert_2^2, \\
\hat{\mathbf{x}}_i^{(m)} &= \mathbf{W}_{\mathrm{dec}}^{(:m)}\,\mathbf{z}_i^{(:m)} + \mathbf{b}_{\mathrm{pre}}.
\end{aligned}
\end{equation*}

During training, some dimensions stop activating for long periods, so they receive no gradients and stop learning. We call them dead dimensions. Following Gao et al.\ \cite{gaoScalingEvaluatingSparse2024}, we add an auxiliary loss that gives them gradients again. A dimension counts as dead after 10,000,000 consecutive samples without activation. The auxiliary loss takes the $k_{\mathrm{aux}} = D/2$ dead dimensions with the largest pre-activations ($D$ is the dimensionality of the embedding, 64 for AlphaEarth) and uses their activations $\mathbf{z}_i^{\mathrm{aux}}$ to fit the residual $\mathbf{e}_i = \mathbf{x}_i - \hat{\mathbf{x}}_i$, that is, what the full SAE has not yet reconstructed. The fitting error is divided by the variance of the residuals themselves, so that the term does not change with the overall size of the residuals ($\bar{\mathbf{e}}$ is their batch mean) \cite{bussmann2025matryoshka}. The total loss is a weighted sum of the two terms:
\begin{equation*}
\begin{aligned}
\mathcal{L}_{\mathrm{aux}} &= \frac{\sum_{i=1}^{B} \lVert \mathbf{e}_i - \mathbf{W}_{\mathrm{dec}}\,\mathbf{z}_i^{\mathrm{aux}} \rVert_2^2}{\sum_{i=1}^{B} \lVert \mathbf{e}_i - \bar{\mathbf{e}} \rVert_2^2}, \\
\mathcal{L} &= \mathcal{L}_{\mathrm{rec}} + \alpha\,\mathcal{L}_{\mathrm{aux}}, \quad \alpha = 1/32.
\end{aligned}
\end{equation*}

\begin{figure}[t]
    \centering
    \includegraphics[width=\linewidth]{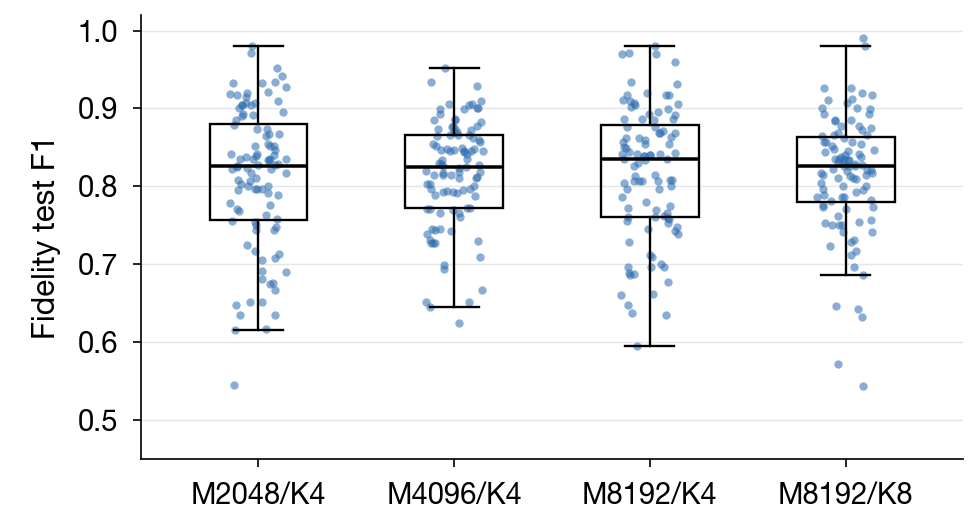}
    \caption{\textbf{The four candidate SAE configurations yield interpretations of equal fidelity.} Each point is the fidelity test F1 of one dimension, 100 per configuration.}
    \label{fig:supp-selection}
\end{figure}

During training, BatchTopK keeps the $B\cdot K$ largest activations across the whole batch, so which dimensions a sample keeps depends on the other samples in the batch. At inference, a fixed threshold $\tau$ is used instead: each sample keeps only the activations above $\tau$, so the encoding no longer depends on the batch \cite{bussmann2024batchtopk}. The threshold $\tau$ is the exponential moving average (coefficient 0.999) of the smallest kept activation at each training step and is then fixed.

\paragraph{Hyperparameter selection.} Using only train and validation data, we select M2048/K4 from 45 Matryoshka BatchTopK configurations, which cross nine dictionary sizes $M \in \{2^{8}, 2^9, \ldots, 2^{16}\}$ with five sparsity levels $K \in \{2, 4, 8, 16, 32\}$, because it gives the best balance between interpretability and compactness. First, it passes all three screening rules: at most 10\% dead dimensions during training, validation $R^2 \geq 0.8$, and the top third of activations covering at least 150 distinct locations for at least half of the dimensions. This coverage provides each such dimension with three disjoint groups of strongly activating locations, 50 each for the fidelity validation and test sets, which serve iterative scoring and final evaluation, and at least 50 more for the discovery set that the agent views (Sec.~\ref{sec:interpretation} of the main paper). Second, the four configurations that pass (M2048/K4, M4096/K4, M8192/K4 and M8192/K8) yield equally accurate interpretations. For each SAE we interpret 100 randomly drawn dimensions, with GPT-5.6 Luna as the agent and the LLM annotator, and the median fidelity test F1 of all four SAEs lies between 0.825 and 0.835 (Kruskal--Wallis $p = 0.98$, Fig.~\ref{fig:supp-selection}). Finally, among these four, M2048/K4 has the smallest dictionary and the highest share of dimensions that meet this coverage condition and can therefore be interpreted and evaluated (86.9\%).

\paragraph{Comparison with a plain BatchTopK SAE.} We also train a plain BatchTopK SAE without nested prefixes ($M = 2{,}048$, $K = 4$, other settings unchanged) and compare it with the Matryoshka SAE. We interpret 100 dimensions drawn at random from those that meet the coverage condition and compare them with all 1,790 Matryoshka concepts. The interpretations of the Matryoshka SAE are significantly better: median fidelity test F1 of 0.839 compared with 0.825 (two-sided Mann--Whitney U test, $p = 0.015$) and shares of faithful interpretations of 96.4\% compared with 90.0\% (Fisher's exact test, $p = 0.005$). The plain BatchTopK SAE ends training with 624 dead dimensions (30.5\%), above the 10\% limit of the screening rules, compared with 96 (4.7\%) for the Matryoshka SAE.

\subsection{Agentic Interpretation}
\label{app:agent}

The agent sees only the RGB image of each location-year (Sec.~\ref{app:data-rgb}) and raster statistics computed from it (such as the mean, percentiles and standard deviation of each band, Sec.~\ref{app:prompt-judge}), with no location information. It interprets a dimension with three disjoint sets of locations (Sec.~\ref{sec:interpretation} of the main paper): the discovery set, from which the agent queries and views samples, the fidelity validation set, which scores candidate interpretations during the run, and the fidelity test set, used only once after the interpretation is final. The locations of the fidelity validation and test sets are drawn at random, and each contributes one location-year, drawn at random when it has several. Positives come from the top third of nonzero activations, and negatives from zero-activation location-years at other locations.

The agent has four actions. \texttt{query\_samples} draws samples from the discovery set, at most 50 per call, in three ways: active samples within a quantile range of activation (the highest quantiles give strongly activating samples and lower quantiles weakly activating ones), random zero-activation samples, and zero-activation samples whose embeddings are closest to those of strongly activating samples. \texttt{view\_samples} shows the agent at most 50 RGB images per call (Sec.~\ref{app:data-rgb}). \texttt{interpretation\_fidelity} scores one candidate interpretation on the fidelity validation set and returns only F1 and the counts of true positives, false positives, true negatives and false negatives (TP, FP, TN, FN). \texttt{finish} ends the run and keeps the candidate interpretation with the highest validation F1, and the agent can call it at any time after scoring at least once.

If the agent does not call \texttt{finish}, the run stops when the validation F1 reaches 1 or fails to improve three times in a row, or when the agent uses up its 10 scoring calls or 50 actions. In every step the agent sees the full text record of its actions and the output of the latest step.

In the final pipeline, the agent and the LLM annotator both use GPT-6 Luna, with temperature 0.6 for the agent and 0 for the LLM annotator (Sec.~\ref{app:prompts}). After the interpretation is final, GPT-6 Luna generates a short label from it and from the mean activation map on 5$^\circ$ cells (Sec.~\ref{app:prompt-label}). Fidelity scoring uses only the interpretation.

\paragraph{Example agent run.} To illustrate the agentic pipeline, we provide an example of how the agent iterates on candidate interpretations for dimension 454 in Fig.~\ref{fig:framework} of the main paper. The agent first uses \texttt{query\_samples} and \texttt{view\_samples} to view strongly activating images, zero-activation images close to them in embedding space, and weakly activating images, and writes a first candidate interpretation describing ``a patchwork of green, brown, and pale harvested or bare-soil plots''. Its validation F1 is 0.84, and the LLM annotator decides that 13 of the 50 zero-activation samples of the fidelity validation set match it (false positives). To reduce false positives, the agent views another set of strongly activating images and narrows the description to ``large, adjoining rectangular or square plots in a regular grid, separated by pale straight dirt tracks'', also mentioning ``circular center-pivot fields'', which raises the F1 to 0.86 and reduces the false positives to 10. A third candidate interpretation that stresses a ``strong geometric grid'' falls back to 0.84. After viewing weakly activating images, the agent broadens the wording, and the fourth candidate interpretation, ``a patchwork of large, adjoining fields, often rectangular and aligned in a regular grid, with some circular center-pivot plots'', reaches an F1 of 0.87, with false negatives falling from 5 to 2. The next two candidate interpretations do not exceed 0.87, so the agent calls \texttt{finish} and keeps the fourth interpretation.

\section{Experimental Details}
\label{app:evaluation}

\subsection{Human Evaluation and Another LLM as the Annotator}
\label{app:human}

\paragraph{Human evaluation.} Fidelity F1 is computed with an LLM annotator. The LLM annotator reads the interpretation and decides, image by image, whether the image matches the interpretation, without seeing the activations. F1 then measures how well these decisions match the actual activations of the dimension. To test whether the LLM annotator is reliable, two of the authors serve as human annotators and independently evaluate the same interpretations, also without seeing the activations, the LLM annotator's decisions or the locations. We evaluate the interpretations of 100 dimensions drawn at random, 25 per Matryoshka level, the same dimensions as in the ablation of Sec.~\ref{sec:ablation} of the main paper. The annotators do two tasks, as described in Sec.~\ref{sec:criteria} of the main paper. They decide for each image whether it matches the interpretation, as the LLM annotator does, and they rate how well the interpretation matches the most strongly activating images, for a total of 2,000 per-image judgments and 200 scale ratings.

\emph{Per-image judgments.} For each dimension, the annotators receive 10 images from its fidelity test set (5 from the top third of activations and 5 with zero activation, in shuffled order) and, without knowing which images are active, decide for each image whether it matches the interpretation. We compute each annotator's fidelity F1 from these judgments, in the same way as from the decisions of the LLM annotator. The annotators' per-image judgments agree closely with the LLM annotator. On these 100 dimensions, the two annotators reach a fidelity F1 of 0.824 [0.788, 0.858] and 0.798 [0.764, 0.832] (95\% intervals from a bootstrap over dimensions), comparable to the 0.814 [0.787, 0.840] of the LLM annotator on the same images. The annotators agree with the LLM annotator on 83.7\% and 83.5\% of images (Cohen's $\kappa = 0.68$ and 0.67), close to the 85.2\% agreement between the two annotators ($\kappa = 0.70$ [0.64, 0.76]).

\emph{Scale ratings.} The annotators view the 10 most strongly activating images of each dimension and rate on a 5-point scale whether the interpretation matches them (1 to 5 stand for ``strongly disagree'', ``disagree'', ``neutral'', ``agree'' and ``strongly agree''), and we compute the Spearman correlation between these ratings and fidelity F1. The scale ratings show that most interpretations match the most strongly activating images of their dimensions, and that higher fidelity F1 goes with higher ratings. The two annotators' mean ratings are 3.88 [3.72, 4.03] and 4.54 [4.39, 4.67] (4.21 pooled), and 76\% and 91\% of dimensions receive a 4 or 5 (84\% pooled). The Spearman correlations between ratings and fidelity F1 are 0.60 [0.46, 0.71] and 0.49 [0.32, 0.62].

\paragraph{Faithfulness threshold.} We call an interpretation \emph{faithful} when its fidelity F1 is at least 0.69. We set this threshold from the human evaluation above. A logistic regression on fidelity F1 estimates the probability that the two annotators give an interpretation a mean rating of at least 4 (``agree''), and this probability reaches 0.5 at a fidelity F1 of 0.69. Above this threshold, the annotators are therefore more likely than not to agree with the interpretation.

\paragraph{Robustness to alternative LLM annotators.} Replacing the LLM annotator with another LLM leaves the results essentially unchanged. On the full fidelity test sets of the same 100 dimensions (10,000 images), GPT-5.6 Sol replaces GPT-6 Luna as the LLM annotator and decides on every image. This yields a fidelity F1 of 0.814 [0.795, 0.832], comparable to the 0.821 [0.805, 0.836] of GPT-6 Luna (95\% intervals from a bootstrap over dimensions). The two LLM annotators agree on 88.3\% of images (Cohen's $\kappa = 0.76$), and the Spearman correlation between their per-dimension fidelity F1 is 0.82.

\begin{table}[t]
    \centering
    \caption{\textbf{Interpretations generated by SAEarth outperform the land-cover map most where landscapes are mixed.}}
    \label{tab:supp-worldcover}
    \footnotesize
    \begin{tabular}{@{}lrcc@{}}
    \toprule
    \begin{tabular}[c]{@{}l@{}}Share in most\\common class\end{tabular} & Concepts & \begin{tabular}[c]{@{}c@{}}Median\\fidelity F1\end{tabular} & \begin{tabular}[c]{@{}c@{}}Mean F1 difference\\{[95\% CI]}\end{tabular} \\
    \midrule
    $\leq 0.5$ & 374 & 0.81 & $+0.273$ [0.259, 0.287] \\
    0.5--0.7 & 501 & 0.84 & $+0.147$ [0.138, 0.157] \\
    0.7--0.9 & 480 & 0.84 & $+0.013$ [0.005, 0.020] \\
    $> 0.9$ & 435 & 0.86 & $-0.037$ [$-0.043$, $-0.031$] \\
    \midrule
    All & 1,790 & 0.84 & $+0.093$ [0.086, 0.100] \\
    \bottomrule
    \end{tabular}
\end{table}
 
\subsection{Interpretations Are More Detailed than Land-Cover Classes}
\label{app:strength}

This test asks whether the interpretations written by the agent describe the dimensions more accurately than off-the-shelf land-cover classes. Each location takes the class of the ESA WorldCover 2021 \cite{zanaga2022worldcover} pixel that contains its coordinate. For each dimension, we take the WorldCover class most common among all its active locations (e.g., Tree cover, counting each location once) and use membership in this class as its interpretation. On the fidelity test set of the dimension, locations of this class count as matching the interpretation and all other locations as not matching. These decisions replace the decisions of the LLM annotator and are compared with the actual activations of the dimension to compute fidelity F1.

Over the 1,790 concepts, the median fidelity F1 is 0.84 for the agent's interpretations and 0.77 for the WorldCover classes. For each concept, we subtract the fidelity F1 of its WorldCover class from that of its interpretation. This difference is 0.093 [0.086, 0.100] on average (95\% interval from a bootstrap over dimensions, paired two-sided Wilcoxon signed-rank test $p = 4.6 \times 10^{-99}$) and is positive for 67\% of the concepts. The difference grows as fewer of a concept's active locations fall in its most common class (Table~\ref{tab:supp-worldcover}). For the 374 concepts with at most half of their active locations in that class, the difference is 0.273 on average ($p = 7.6 \times 10^{-62}$). For the 435 concepts with more than 90\% in that class, it is $-0.037$ on average ($p = 2.2 \times 10^{-26}$), mainly for classes such as water or snow and ice, which WorldCover already maps accurately. The interpretations thus describe landscapes in significantly finer detail than land-cover classes, and their advantage is largest where landscapes are mixed.

\begin{table}[t]
    \centering
    \caption{\textbf{On both embeddings, sparse SAEarth representations are the most interpretable, and the SAE reconstructs best.} Fidelity is the median fidelity test F1, Faithful the share of dimensions with a fidelity test F1 of at least 0.69, and Reconstruction the $R^2$ with only 4 dimensions per location. Bold and underlined mark the best and second best within each embedding.}
    \label{tab:supp-baselines}
    \footnotesize
    \setlength{\tabcolsep}{3.5pt}
    \begin{tabular}{@{}lrccc@{}}
    \toprule
    Method & Dimensions & Fidelity & \begin{tabular}[c]{@{}c@{}}Faithful\\(\%)\end{tabular} & \begin{tabular}[c]{@{}c@{}}Reconstruction\\($R^2$)\end{tabular} \\
    \midrule
    \multicolumn{5}{@{}l}{AlphaEarth} \\
    \multicolumn{5}{@{}l}{\hspace{0.5em}\textit{SAEarth}} \\
    \hspace{1.5em}SAE & 2,048 & \underline{0.839} & \underline{96.4} & \textbf{0.87} \\
    \hspace{1.5em}k-means & 2,048 & \textbf{0.861} & \textbf{98.0} & \underline{0.81} \\
    \addlinespace[2pt]
    \multicolumn{5}{@{}l}{\hspace{0.5em}\textit{Baselines}} \\
    \hspace{1.5em}Raw dimensions & 64 & 0.747 & 64.1 & 0.31 \\
    \hspace{1.5em}Random directions & 64 & 0.761 & 78.1 & 0.30 \\
    \hspace{1.5em}PCA & 64 & 0.743 & 60.9 & 0.50 \\
    \hspace{1.5em}ICA & 64 & 0.758 & 68.8 & 0.75 \\
    \hspace{1.5em}NMF & 64 & 0.664 & 42.2 & 0.41 \\
    \hspace{1.5em}Random directions & 2,048 & 0.750 & 72.0 & 0.55 \\
    \midrule
    \multicolumn{5}{@{}l}{TESSERA} \\
    \multicolumn{5}{@{}l}{\hspace{0.5em}\textit{SAEarth}} \\
    \hspace{1.5em}SAE & 2,048 & \underline{0.817} & \underline{92.7} & \textbf{0.73} \\
    \hspace{1.5em}k-means & 2,048 & \textbf{0.847} & \textbf{95.0} & 0.61 \\
    \addlinespace[2pt]
    \multicolumn{5}{@{}l}{\hspace{0.5em}\textit{Baselines}} \\
    \hspace{1.5em}Raw dimensions & 128 & 0.681 & 46.9 & 0.20 \\
    \hspace{1.5em}Random directions & 128 & 0.708 & 60.2 & 0.19 \\
    \hspace{1.5em}PCA & 128 & 0.627 & 23.4 & 0.45 \\
    \hspace{1.5em}ICA & 128 & 0.707 & 53.9 & \underline{0.64} \\
    \hspace{1.5em}NMF & 128 & 0.598 & 3.1 & 0.33 \\
    \hspace{1.5em}Random directions & 2,048 & 0.681 & 48.0 & 0.32 \\
    \bottomrule
    \end{tabular}
\end{table}
 
\subsection{Alternative Ways to Generate the Representation}
\label{app:baselines}

\paragraph{k-means.} Besides the SAE, SAEarth can generate sparse representations with k-means. We fit k-means on all train rows ($k = 2{,}048$, Lloyd's algorithm with k-means++ initialization, run to convergence) and reconstruct each sample by the center of its cluster. To represent each sample as a sparse 2,048-dimensional vector like the SAE, we treat each cluster as a dimension. A sample is nonzero only on its own cluster, where its value is its cosine similarity with the cluster center, which grows toward the center, and zero on the other 2,047 clusters. To interpret and evaluate these dimensions, the fidelity sets are drawn as for SAE dimensions (Sec.~\ref{sec:interpretation} of the main paper). The 50 positives (active samples) of each set come from the top third of nonzero activations, that is, the samples closest to the cluster center, and the 50 negatives (zero-activation samples) from samples outside the cluster.

\paragraph{Dense baselines.} \emph{Raw dimensions} are the original dimensions of the embedding (64 for AlphaEarth, which we describe below, and 128 for TESSERA). PCA and ICA are both fit with 64 components on the train split. Following Benson et al.\ \cite{benson2026decomposing}, NMF first shifts every dimension by its training minimum and then fits 64 atoms on 100,000 randomly drawn train rows. Each sample is reconstructed as a weighted sum of these 64 atoms, and the weights with the smallest reconstruction error are its values on the atoms. \emph{Random directions} are random unit vectors, and we use two sets as two baselines: 64, matching the dimensionality of the embedding (reported in Table~\ref{tab:criteria} of the main paper), and 2,048, matching the dictionary size of the SAE, which tests whether the advantage of the SAE comes only from having more dimensions (reported in Table~\ref{tab:supp-baselines}).

\paragraph{Interpreting the baselines.} For a fair comparison, we interpret the dimensions of every representation with the same agent and the same fidelity evaluation. We interpret all concepts of the SAE (1,790 for AlphaEarth and 1,719 for TESSERA), 100 randomly drawn dimensions each of k-means and the 2,048 random directions, and all dimensions of the other baselines. This requires each dimension to have a group of active samples (positives) and a group of inactive samples (negatives). SAE and k-means dimensions are sparse, with most samples at zero, so positives come from the top third of nonzero activations and negatives from zero-activation samples (Sec.~\ref{sec:interpretation} of the main paper). Dense dimensions take a value on every sample and have no natural zero, so we set the lowest third of rows of each dense dimension to zero and draw the negatives from them. Positives come from the 1,165 highest-valued rows, the median number of rows in the top third of nonzero activations of an SAE dimension (1,228 for TESSERA), so that the positives of both kinds of representation come from pools of similar size. The positives and negatives of dense dimensions thus lie at opposite ends of the values and are easier to tell apart than those of the SAE and k-means, whose negatives come from all zero-activation samples, so this setting favors the dense baselines. Even so, on AlphaEarth the SAE and k-means have a significantly higher fidelity test F1 than every dense representation (Table~\ref{tab:supp-baselines}, one-sided Mann--Whitney U test, $p < 0.001$).

\paragraph{Reconstruction.} Reconstruction $R^2$ measures how well a representation recovers the original 64-dimensional AlphaEarth embedding (128-dimensional for TESSERA) from only a few dimensions, that is, how much of the information in the embedding it retains. The reconstruction $R^2$ in Table~\ref{tab:criteria} of the main paper uses only 4 dimensions per location, matching the 4 active dimensions of the SAE at each location. For dense representations, we pick the 4 dimensions that reconstruct best at each location separately. The raw dimensions are mutually orthogonal, as are the PCA components, so the 4 with the largest absolute values at that location are optimal. The directions of ICA, NMF and random directions are not mutually orthogonal, so we use orthogonal matching pursuit, which repeatedly adds the direction most correlated with the current reconstruction error until 4 are chosen. This amounts to a separate search, at each location, for the 4 dimensions of a dense representation that reconstruct best. The SAE uses the active dimensions that its trained encoder gives, with no such per-location search, so this comparison favors dense representations. Even so, the $R^2$ of every dense representation stays below that of the SAE (Table~\ref{tab:criteria} of the main paper), and on AlphaEarth the $R^2$ of the SAE is significantly higher than that of ICA, the best dense representation (block bootstrap over 1$^\circ$ cells, $p < 0.001$). Concurrent work by Benson et al.\ \cite{benson2026decomposing} instead uses the same 4 dimensions at every location (e.g., the first 4 principal components of PCA). In that case, the $R^2$ of dense representations is 0.07--0.29 on AlphaEarth and 0.03--0.27 on TESSERA, far below those in Table~\ref{tab:criteria} of the main paper.

\begin{table*}[t]
    \centering
    \caption{\textbf{Interpretations of the same dimension by the full agent and by Top-k one-shot.} The upper block shows randomly drawn dimensions, and the lower block the dimensions with the largest gap in fidelity test F1. L1--L4 give the Matryoshka level.}
    \label{tab:supp-interp-compare}
    \footnotesize
    \setlength{\tabcolsep}{4pt}
    \begin{tabular}{@{}l c l p{0.535\linewidth} c@{}}
    \toprule
    Dimension & Strongly activating images & Method & Interpretation & Test F1 \\
    \midrule
    \multicolumn{5}{@{}l}{\textit{Randomly drawn}} \\
    \#451 (L3) & \multirow{2}{*}{\includegraphics[width=0.45in]{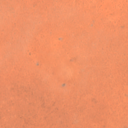}\,\includegraphics[width=0.45in]{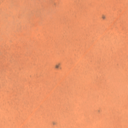}} & Full agent & \raggedright A nearly continuous expanse of rust-orange to reddish-brown open ground fills the view, with fine granular mottling and scattered tiny dark specks or low patches. The surface varies from smooth and dusty to more densely stippled, sometimes with faint irregular lighter or darker streaks; little other land cover is visible. & 0.96 \\
     & & Top-k one-shot & \raggedright Broad, nearly uniform expanses of orange-red bare ground dominate the imagery, with a fine mottled or grainy surface and occasional tiny dark specks or sparse shrubs. Some areas show faint winding drainage traces, shallow ridges, or subtle patches of darker scrub, but little dense vegetation or built cover. & 0.92 \\
    \addlinespace
    \#185 (L2) & \multirow{2}{*}{\includegraphics[width=0.45in]{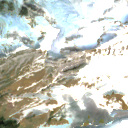}\,\includegraphics[width=0.45in]{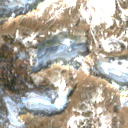}} & Full agent & \raggedright Rugged, strongly dissected mountain terrain fills the scene, with sharp ridges, steep slopes, and branching gullies or valleys creating a high-contrast, irregular texture. Surfaces range from dark green forested slopes to tan, gray, and brown bare rock or soil, with bright snow and ice appearing in some areas but not consistently; surrounding land cover is sparse alpine vegetation or exposed terrain. & 0.76 \\
     & & Top-k one-shot & \raggedright Snow and ice cover rugged, high-relief mountain terrain, forming bright white and pale blue patches and elongated bands along ridges, peaks, and steep valleys. The snow is interspersed with exposed tan, gray, and brown rock and darker green or brown vegetated slopes, with branching drainage and ridge patterns visible through thinner or absent snow. & 0.70 \\
    \midrule
    \multicolumn{5}{@{}l}{\textit{Largest gains}} \\
    \#82 (L1) & \multirow{2}{*}{\includegraphics[width=0.45in]{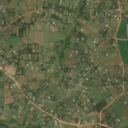}\,\includegraphics[width=0.45in]{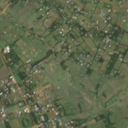}} & Full agent & \raggedright The imagery shows a predominantly green-to-brown rural landscape with irregular patches of vegetation, scrub, and cultivated land, often crossed by thin pale winding tracks or roads. Small scattered clearings and occasional clustered buildings appear within the vegetation; in some tiles the terrain is drier and more visibly divided into fields. & 0.77 \\
     & & Top-k one-shot & \raggedright A patchwork of small, irregular green and brown agricultural fields, divided by narrow boundaries and scattered with tiny pale-roofed buildings. Thin tan roads wind and branch through the fields, often linking compact village clusters; occasional darker wooded patches or narrow waterways interrupt the cultivated landscape. & 0.42 \\
    \addlinespace
    \#1649 (L4) & \multirow{2}{*}{\includegraphics[width=0.45in]{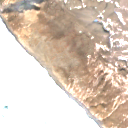}\,\includegraphics[width=0.45in]{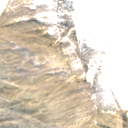}} & Full agent & \raggedright Extensive bright white snow and ice dominate the scene, often nearly washing out the underlying landscape. Sparse tan-brown rocky ridges and blue-gray shadows or ice appear as irregular branching streaks and patches across the pale surface, with little vegetation or other land cover visible. & 0.82 \\
     & & Top-k one-shot & \raggedright Rugged, high-relief mountain terrain with long parallel ridges and deeply incised branching gullies, often streaked or capped by bright white snow and ice. Exposed slopes appear brown, gray, or ochre, with sharp light-dark contrasts; the surrounding landscape is largely barren alpine rock, sometimes bordered by snowfields or blue water. & 0.50 \\
    \bottomrule
    \end{tabular}
\end{table*}
 
\subsection{Ablations of the Agentic Interpretation}
\label{app:ablation}

The ablation compares the full agent with four alternatives (Sec.~\ref{sec:baselines} of the main paper). \emph{No feedback} sees no validation scores, \emph{No sample choice} cannot query on its own and views only a set of images drawn in advance, \emph{No feedback or choice} removes both, and \emph{Top-k one-shot} views only the 50 most strongly activating images and writes one interpretation in a single pass. The differences between the full agent and each alternative are tested with a two-sided paired bootstrap over dimensions (Bonferroni correction for 4 comparisons), with results in Fig.~\ref{fig:fidelity} of the main paper.

The alternatives are implemented as follows. \emph{No feedback} has no scores to compare, so its last candidate interpretation is its final result. The zero-activation images of \emph{No sample choice} are split equally between images close in embedding space and random ones, and \emph{No feedback or choice} views the same set. For a controlled comparison, all methods share the same pacing and stopping rules. The full agent also cannot end a run on its own, and makes at most 20 queries or views before the first scoring call and at most 10 between two consecutive scoring calls. In this setting, the median fidelity test F1 of the full agent (0.833) is comparable to that of the final pipeline (0.828).

To show how the interpretations of the full agent differ from those of the common Top-k one-shot approach, Table~\ref{tab:supp-interp-compare} compares the interpretations that the two produce for the same dimensions. The upper block shows dimensions drawn at random from the 100 dimensions of the ablation, and the lower block the dimensions where the fidelity test F1 of the full agent most exceeds that of \emph{Top-k one-shot}. While on average the full agent yields only moderate (although statistically significant) improvements in fidelity, on some dimensions it yields very large gains and clearly different interpretations.

\begin{figure*}[t]
    \centering
    \includegraphics[width=\linewidth]{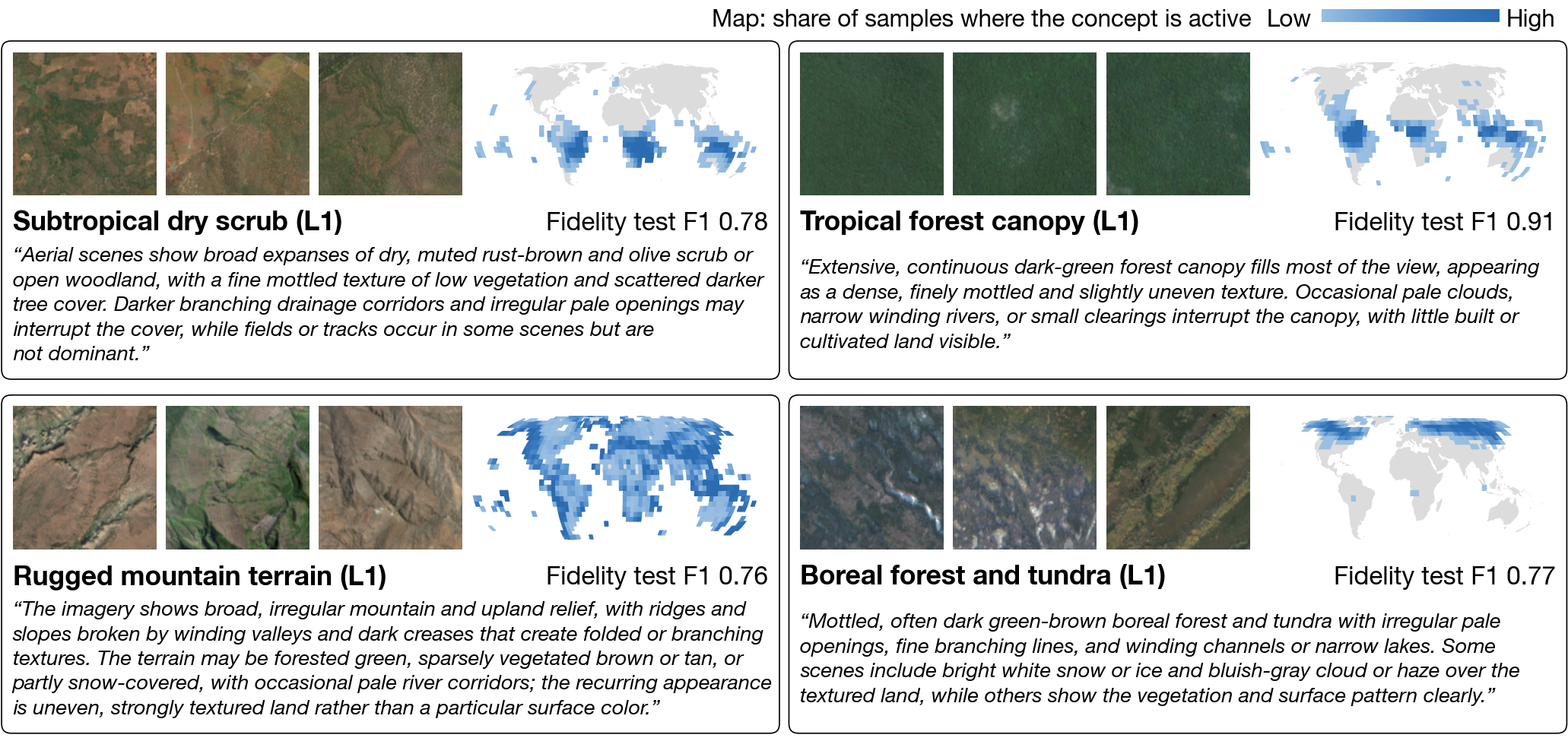}
    \caption{\textbf{The four concepts with the largest activation mass in AlphaEarth.} Each card shows three typical strongly activating images, a map of the share of location-years per 5$^\circ$ cell where the concept activates, the short label with its Matryoshka level, the fidelity test F1 and the full interpretation.}
    \label{fig:supp-gallery}
\end{figure*}

\begin{figure}[t]
    \centering
    \includegraphics[width=\linewidth]{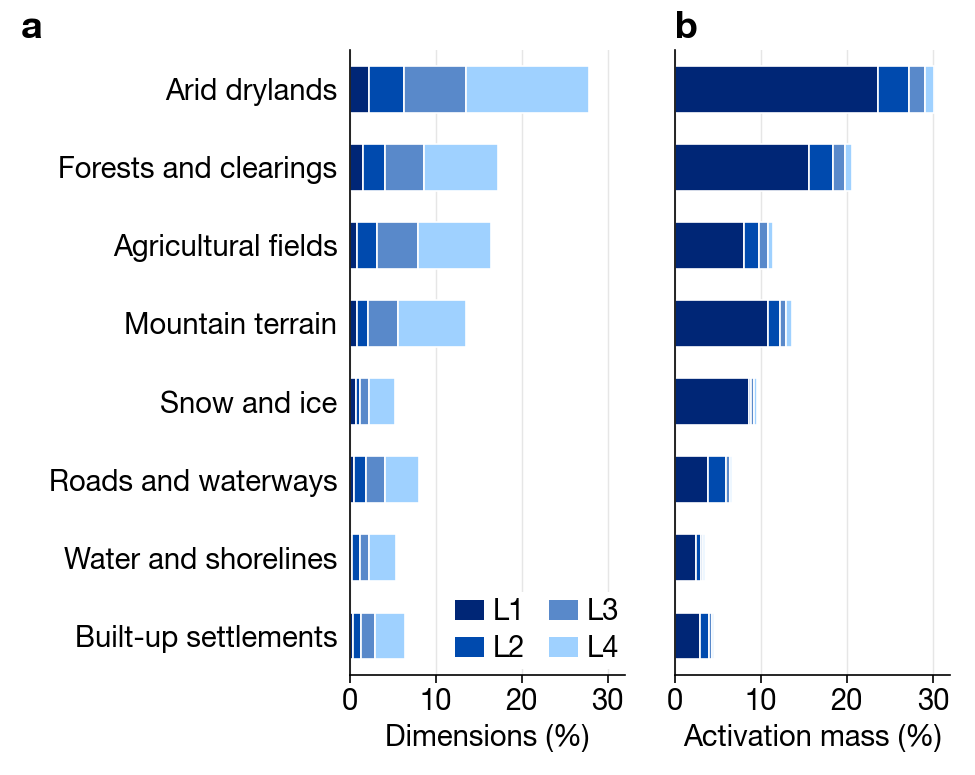}
    \caption{\textbf{Drylands and forests hold the most dimensions and activation mass of AlphaEarth.} \textbf{(a)} Share of each theme among all dimensions. \textbf{(b)} Share of each theme in the activation mass. Both are stacked by Matryoshka level (L1--L4).}
    \label{fig:supp-theme-share}
\end{figure}

\begin{figure*}[t]
    \centering
    \includegraphics[width=\linewidth]{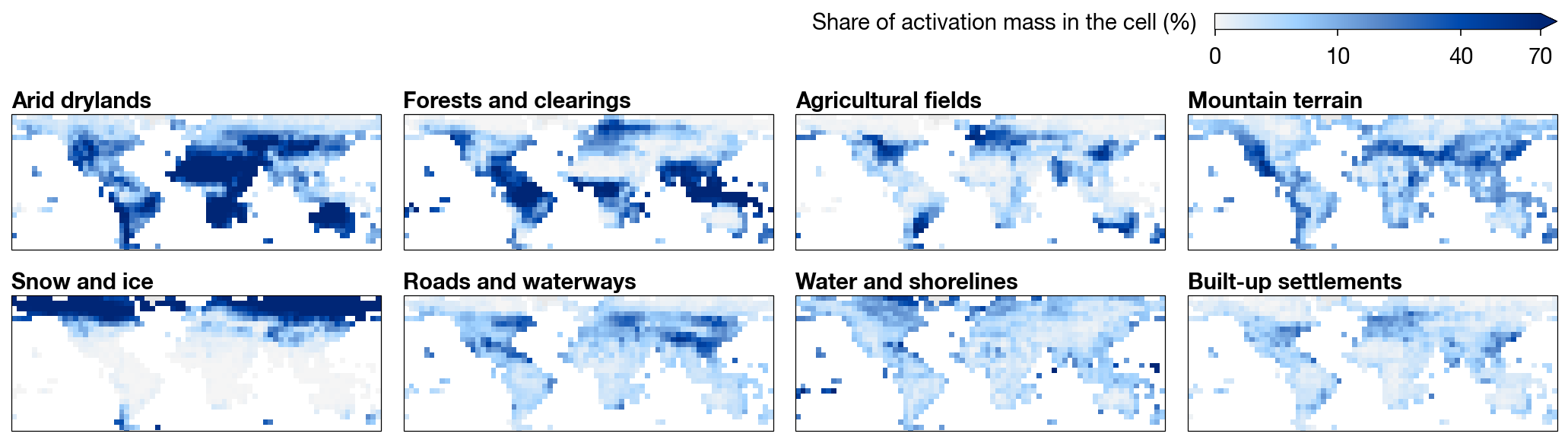}
    \caption{\textbf{Each AlphaEarth theme is active in the regions its name describes.} Each map shows the share of one joint theme in the activation mass of each 5$^\circ$ cell, for cells with at least 100 location-years.}
    \label{fig:supp-theme-maps}
\end{figure*}

\section{Concepts Learned from AlphaEarth}
\label{app:encodes}
\label{app:themes}

SAEarth decomposes the AlphaEarth embedding into concepts with interpretations, so we can read directly what land-surface content AlphaEarth encodes and how much weight each kind of content carries. We measure this weight by \emph{activation mass}, the sum of a dimension's activations over all location-years as a share of the sum over all 2,048 dimensions. The decoder vector of every dimension has unit length, so activations can be added across dimensions. The four concepts with the largest activation mass are ``Subtropical dry scrub'' (\#29), ``Tropical forest canopy'' (\#75), ``Rugged mountain terrain'' (\#16) and ``Boreal forest and tundra'' (\#42) (Fig.~\ref{fig:supp-gallery}).

While the granularity that the individual SAE concepts provide is useful for fine-grained analysis, it is also useful to group concepts with similar interpretations into broader \emph{themes}. Specifically, we encode all interpretations of both embeddings (1,790 for AlphaEarth and 1,719 for TESSERA) with all-mpnet-base-v2 \cite{reimers2019sentencebert}, apply Ward clustering \cite{ward1963hierarchical} and, among $k = 8$--20, take $k = 8$, the value with the highest silhouette \cite{kaufman1990finding}. This gives 8 joint themes, which GPT-6 Luna names (Sec.~\ref{app:prompt-theme}). The theme shares in Sec.~\ref{sec:encodes} of the main paper and in this section all use these 8 joint themes. The Ukraine analysis of Sec.~\ref{sec:downstream} of the main paper (Sec.~\ref{app:ukraine}) involves only AlphaEarth, so it instead uses the 9 themes ($k = 9$) from clustering the 1,790 AlphaEarth interpretations alone in the same way: ``Arid drylands'', ``Forests, clearings and tracks'', ``Snow and ice'', ``Agricultural fields'', ``Mountain terrain'', ``Tropical forests'', ``Waterways and shorelines'', ``Built-up settlements'' and ``Roads and tracks''. Five of them share names with joint themes but contain different concepts. For example, the ``Agricultural fields'' theme of Sec.~\ref{sec:downstream} of the main paper has 274 concepts and the joint theme of the same name 294.

Among the 8 joint themes, both the dimensions and the activation mass of AlphaEarth concentrate in ``Arid drylands'' and ``Forests and clearings'' (30.2\% and 20.5\% of the activation mass, Fig.~\ref{fig:supp-theme-share}). ``Agricultural fields'' takes 16\% of the dimensions, more than their share of the activation mass (11\%), so cropland is split into many concepts. Each theme is active in the regions its name describes. For example, ``Arid drylands'' concentrates in the Sahara, the Arabian Peninsula and inland Australia, ``Forests and clearings'' in the Amazon, the Congo Basin and Southeast Asia, and ``Snow and ice'' at high latitudes (Fig.~\ref{fig:supp-theme-maps}).

Across Matryoshka levels, the later the level, the rarer and more local its concepts, and most of them subdivide a concept of an earlier level (Table~\ref{tab:supp-levels}). We measure how local a concept is by its radius of gyration, the root mean square great-circle distance of its active locations from their spherical center, and by its variance within 10~km, from splitting its variance into four distance bands with H3 \cite{brodsky2018h3} cells of about 10, 70 and 480~km \cite{oliver1986combining} and estimated with the unbiased $\varepsilon^2$ \cite{kelley1935unbiased}.\begin{table}[t]
    \centering
    \caption{\textbf{Later levels hold rarer concepts that vary over shorter distances and refine earlier ones.} Active locations, radius of gyration, co-activation with the parent and variance within 10~km are medians over the dimensions of each level. Recon.\ $R^2$ ($\leq$ level) is the validation reconstruction $R^2$ with all dimensions up to that level, so the L4 column is the full dictionary.}
    \label{tab:supp-levels}
    \footnotesize
    \setlength{\tabcolsep}{4pt}
    \begin{tabular}{@{}lrrrr@{}}
    \toprule
     & L1 & L2 & L3 & L4 \\
    \midrule
    Dimensions & 128 & 256 & 512 & 1,152 \\
    Interpreted & 128 & 248 & 467 & 947 \\
    Active locations & 92,389 & 14,141 & 3,753 & 1,226 \\
    Radius of gyration (km) & 4,619 & 3,382 & 2,015 & 1,678 \\
    Co-active with parent & -- & 0.62 & 0.91 & 0.97 \\
    Variance within 10 km & 0.34 & 0.63 & 0.76 & 0.87 \\
    Recon.\ $R^2$ ($\leq$ level) & 0.763 & 0.831 & 0.856 & 0.871 \\
    \bottomrule
    \end{tabular}
\end{table}
 We call the concept of an earlier level that is most often active together with a concept its \emph{parent}. The median share of a concept's active location-years on which its parent is also active rises from 0.62 (L2) to 0.97 (L4).

\begin{figure*}[t]
    \centering
    \includegraphics[width=\linewidth]{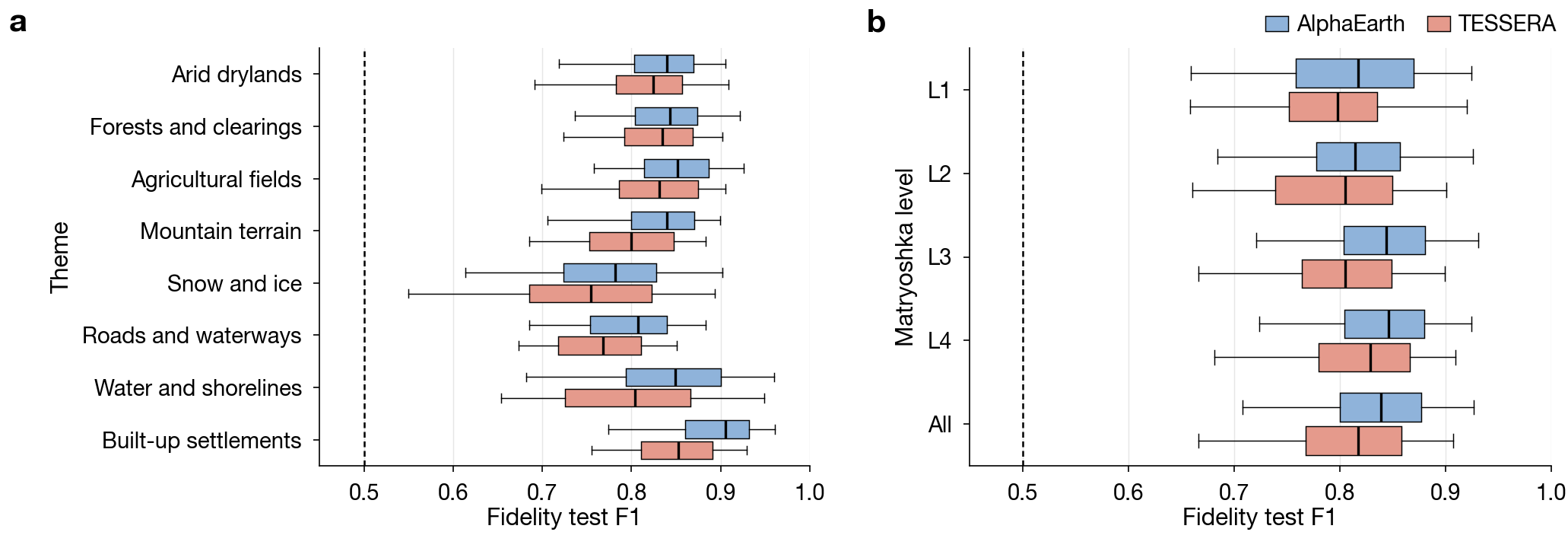}
    \caption{\textbf{On both embeddings, the interpretations stay accurate in every joint theme and at every level.} Fidelity test F1 of AlphaEarth and TESSERA, \textbf{(a)} grouped by theme and \textbf{(b)} by Matryoshka level, with All covering all dimensions. Boxes span the interquartile range, whiskers the 5th to 95th percentiles, and the dashed line marks the F1 of random guessing (0.5).}
    \label{fig:supp-tessera}
\end{figure*}

\begin{figure*}[t]
    \centering
    \includegraphics[width=\linewidth]{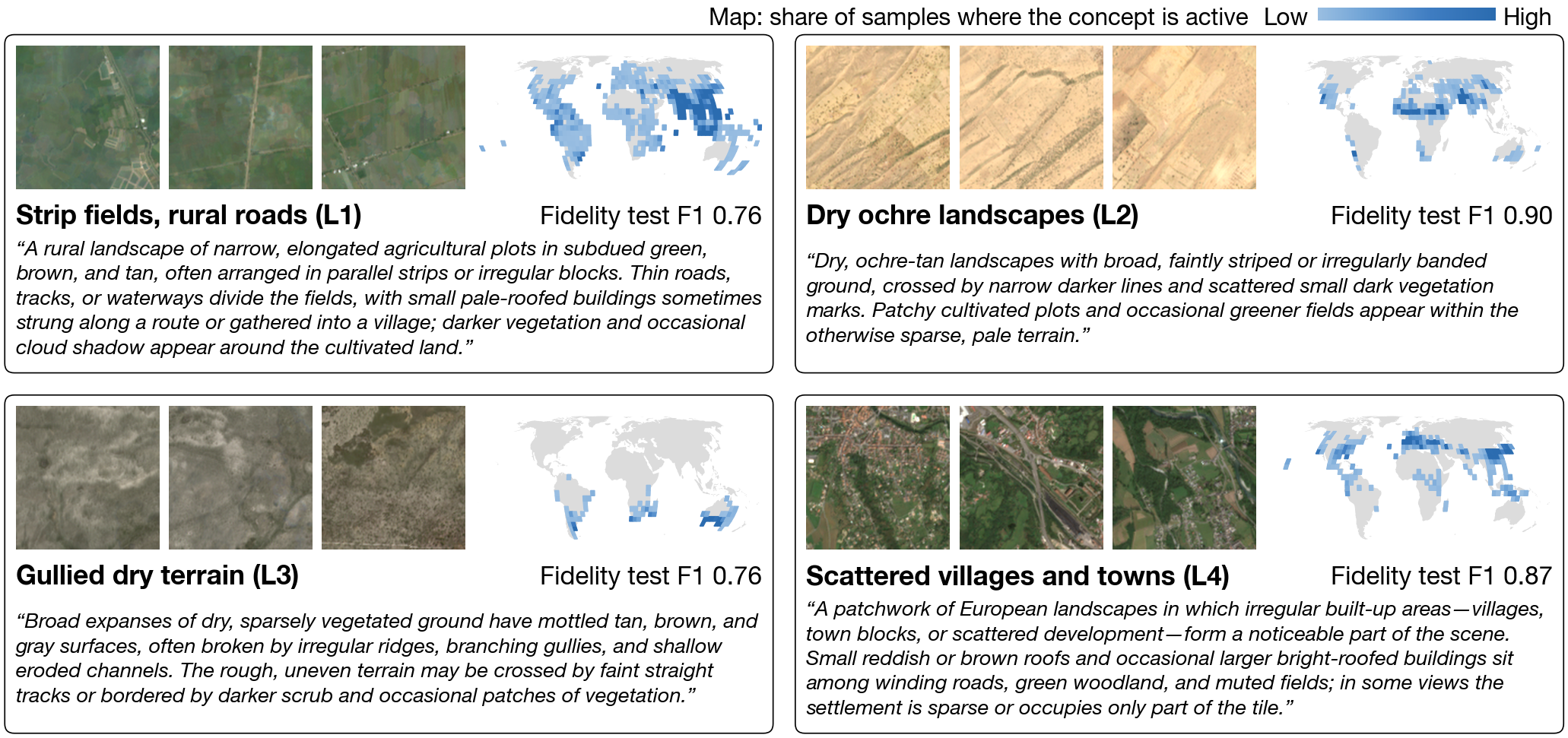}
    \caption{\textbf{Randomly chosen SAE dimensions learned from TESSERA are also accurately described by their interpretations.} One TESSERA SAE dimension is drawn at random from each Matryoshka level. Each card shows three typical strongly activating images, a map of the share of activating location-years per 5$^\circ$ cell, the short label, Matryoshka level, fidelity test F1 and interpretation.}
    \label{fig:supp-tessera-random}
\end{figure*}

\section{Generalization to TESSERA}
\label{app:tessera}

To test whether SAEarth works equally well on other Earth embeddings, we apply the full pipeline unchanged to TESSERA \cite{feng2025tessera}. Both embeddings use the same locations, years and train/validation/test split (Sec.~\ref{app:data-embeddings}), and TESSERA uses only the 98.3\% of location-years with values. The AlphaEarth embeddings have unit length, and the TESSERA embeddings are first scaled to unit length \cite{benson2026decomposing}. The SAE reuses the configuration selected on AlphaEarth (Matryoshka BatchTopK, $M = 2{,}048$, $K = 4$) without reselection on TESSERA. It is trained on the train split alone and reaches a validation reconstruction $R^2$ of 0.726. Following the condition of Sec.~\ref{sec:interpretation} of the main paper, we interpret the dimensions whose top third of nonzero activations covers at least 150 distinct locations, 1,719 in total.

\paragraph{TESSERA concepts are nearly as faithful as AlphaEarth's.} Of the 1,719 TESSERA dimensions, 1,594 (92.7\%) are faithful (fidelity test F1 of at least 0.69), close to the 96.4\% of AlphaEarth (Fig.~\ref{fig:supp-tessera}). The median fidelity test F1 is 0.817 (0.839 for AlphaEarth), and faithful dimensions carry 90.8\% of the activation mass (92.4\% for AlphaEarth). Grouped by Matryoshka level or by joint theme, the median fidelity test F1 of every group is at least 0.75 in both embeddings (Fig.~\ref{fig:supp-tessera}). Following Fig.~\ref{fig:gallery} of the main paper, Fig.~\ref{fig:supp-tessera-random} shows one randomly drawn TESSERA concept from each Matryoshka level.

\paragraph{Sparse representations also outperform the baselines on TESSERA.} The comparison with baselines on TESSERA matches that on AlphaEarth. The SAE and k-means reach the highest median fidelity test F1, and the SAE also reconstructs best (Table~\ref{tab:supp-baselines}).

\begin{figure}[t]
    \centering
    \includegraphics[width=\linewidth]{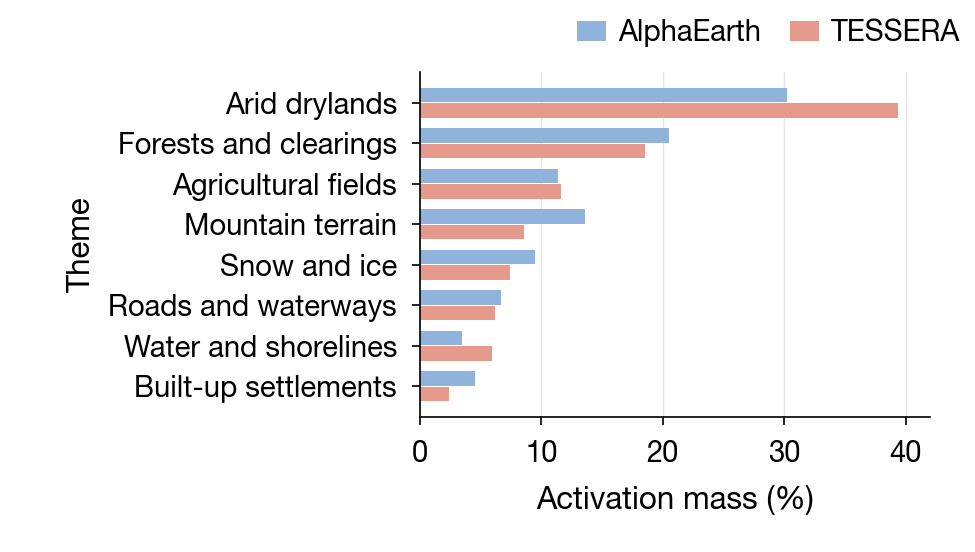}
    \caption{\textbf{Concepts in both embeddings concentrate in drylands and forests.} Share of activation mass in each theme. The 8 themes jointly cluster the interpretations of both embeddings.}
    \label{fig:supp-encodes}
\end{figure}

\paragraph{Both embeddings encode similar themes.} In both embeddings, the two joint themes (Sec.~\ref{app:encodes}) with the most activation mass are ``Arid drylands'' (TESSERA 39.4\%, AlphaEarth 30.2\%) and ``Forests and clearings'' (18.6\% and 20.5\%, Fig.~\ref{fig:supp-encodes}). The other themes differ slightly in share. For example, TESSERA has a larger share of ``Water and shorelines'' (5.9\% vs.\ 3.5\%) and smaller shares of ``Mountain terrain'' and ``Built-up settlements'' (8.6\% vs.\ 13.6\% and 2.4\% vs.\ 4.5\%).

\section{Downstream Tasks}
\label{app:downstream}

This section tests the representations of SAEarth on downstream tasks: how much information they retain as inputs for prediction, and whether their concepts can describe what happened on the land surface. On all four labeled prediction tasks, the SAE representation outperforms the equally sparse k-means representation (Table~\ref{tab:supp-downstream}). Throughout this section, the three inputs to the prediction models are called the SAE representation, the k-means representation and the full embedding, the last being the complete 64-dimensional AlphaEarth embedding, labeled AEF-64 (full embedding) in Table~\ref{tab:downstream} of the main paper. Secs.~\ref{app:dhs}--\ref{app:forest-loss} present these four tasks in turn. Sec.~\ref{app:ukraine} presents the analysis of the war in Ukraine in Sec.~\ref{sec:downstream} of the main paper, which has no labels and is not a prediction task. It uses the concepts directly to describe how the land near the front line changed from before to after the war. This analysis involves only AlphaEarth, so it uses the 9 themes from clustering the AlphaEarth interpretations alone in place of the 8 joint themes (both in Sec.~\ref{app:encodes}).

\begin{table*}[t]
    \centering
    \caption{\textbf{The SAE outperforms k-means on every downstream task.} Wealth is the XGBoost $r^2$ with the control variables.}
    \label{tab:supp-downstream}
    \footnotesize
    \begin{tabular}{@{}lrcccc@{}}
    \toprule
    Input & Dimensions & Wealth ($r^2$) & Land cover (bal.\ acc.) & Crop type (bal.\ acc.) & Forest loss (AUC) \\
    \midrule
    Full embedding & 64 & 0.691 & 0.692 & 0.626 & 0.96 \\
    SAE representation & 2,048 & 0.688 & 0.637 & 0.576 & 0.93 \\
    k-means representation & 2,048 & 0.651 & 0.551 & 0.505 & 0.85 \\
    \bottomrule
    \end{tabular}
\end{table*}
 
\subsection{Wealth Prediction}
\label{app:dhs}
\begin{table}[t]
    \centering
    \caption{\textbf{Adding the SAE representation to the control variables improves wealth prediction about as much as adding the full embedding.} Each cell is the pooled Pearson $r^2$ of XGBoost, and Gain is the increment over controls only (95\% CIs).}
    \label{tab:supp-dhs}
    \footnotesize
    \begin{tabular}{@{}lcc@{}}
    \toprule
    Input & With controls & Gain over controls \\
    \midrule
    Controls only & 0.594 & -- \\
    Full embedding & 0.691 & $+0.098$ [$-0.007$, 0.223] \\
    SAE representation & 0.688 & $+0.094$ [$-0.012$, 0.215] \\
    k-means representation & 0.651 & $+0.057$ [$-0.007$, 0.130] \\
    \bottomrule
    \end{tabular}
\end{table}
 
\paragraph{Task.} The Demographic and Health Surveys (DHS) \cite{icf2024dhs} are nationally representative household surveys in low- and middle-income countries that record the assets households own, and the asset wealth index computed from them is a common label for wealth prediction from satellite imagery \cite{yeh2020using}. The task is to predict the harmonized asset wealth index of each DHS cluster, a village or an urban neighborhood. The sample contains 17,389 clusters from 33 surveys in 30 countries. We also test whether the representations improve prediction beyond the control variables common in prior work \cite{aiken2023fairness,chi2022microestimates,jeanCombiningSatelliteImagery2016,yeh2020using} (VIIRS nightlights \cite{elvidge2021viirs}, WorldPop population density \cite{bondarenko2025worldpop} and urban status). WorldPop does not cover 60 of the clusters, so the models with control variables use the other 17,329.

\paragraph{Method.} Each cluster corresponds to a region $r$, a 5.12~km square centered on its coordinates, with the embeddings of the survey year sampled every 128~m (1,600 pixels). The SAE encoder $f_{\mathrm{SAE}}$ first encodes the embedding $\mathbf{x}_p$ of each pixel $p$ in the region separately, and the activations are then averaged over the region:
\begin{equation*}
\bar{\mathbf{z}}_r = \frac{1}{|P_r|}\sum_{p \in P_r} f_{\mathrm{SAE}}(\mathbf{x}_p),
\end{equation*}
where $P_r$ is the set of pixels in region $r$. Encoding before averaging preserves the composition of concepts within the region, and the k-means representation and the full embedding are likewise averaged within the region.

Clusters are split by country into 5 folds \cite{yeh2020using}. In turn we fit on four folds (three as train and one as validation, in rotation) and predict the held-out clusters. In each fold, a Lasso fit on the train split (penalty chosen by validation root mean square error, RMSE) selects the relevant dimensions. The SAE representation selects among the 1,790 concepts, the k-means representation among the 2,048 clusters, and the full embedding uses all 64 dimensions.

The predictor is XGBoost \cite{chen2016xgboost} (100 hyperparameter candidates per fold), tuned by validation RMSE and refit on train + validation. The metric is the Pearson $r^2$ of all held-out predictions pooled, with 95\% intervals from a paired bootstrap over the 30 countries (5,000 draws).

\paragraph{Results.} Beyond the control variables, adding the SAE representation raises the $r^2$ of wealth prediction about as much as adding the full embedding, and more than adding the k-means representation (Table~\ref{tab:supp-dhs}). The control variables alone reach an $r^2$ of 0.594, and adding the SAE representation raises it to 0.688 ($+0.094$ [$-0.012$, 0.215]). Adding the full embedding and the k-means representation to the control variables yields 0.691 ($+0.098$ [$-0.007$, 0.223]) and 0.651 ($+0.057$ [$-0.007$, 0.130]), respectively.

\subsection{Land-Cover Classification}
\label{app:landcover}

\paragraph{Task.} GLanCE \cite{stanimirova2023glance} is a global land-cover training dataset covering 1984--2020, in which each sample is a coordinate point with a land-cover class label. The task is to predict the land-cover class of a point from the representation of the 10~m pixel that contains it, among 11 classes: water, developed, soil, rock, sand, deciduous forest, evergreen forest, mixed forest, shrub, grassland and agriculture. We use the GLanCE samples of the AlphaEarth \cite{brown2025alphaearth} evaluation suite and its train and test split, with 300 training points per class (3,300 in total) and 31,585 test points, and each point uses the representation of its label year (2017--2020).

\paragraph{Method.} We first select the dimensions relevant to the task with an L1-regularized multinomial logistic regression on the training set. The SAE representation selects among the 1,790 concepts, the k-means representation among the 2,048 clusters, and the full embedding uses all 64 dimensions. The predictor is a logistic regression fit on the selected dimensions. The metric is the balanced accuracy on the test set, the mean recall over classes, with 95\% intervals from a bootstrap over test points (5,000 draws).

\paragraph{Results.} The SAE representation classifies land cover more accurately than the k-means representation and retains about 91\% of the accuracy of the full embedding (measured above the chance level of 1/11, Table~\ref{tab:supp-downstream}). The three reach balanced accuracies of 0.637 [0.630, 0.645], 0.551 [0.544, 0.559] and 0.692 [0.685, 0.700]. The SAE representation uses only the 354 concepts that L1 selects, and the k-means representation uses 1,207 clusters.

\subsection{Crop-Type Classification}
\label{app:crops}
\begin{figure}[t]
    \centering
    \includegraphics[width=\linewidth]{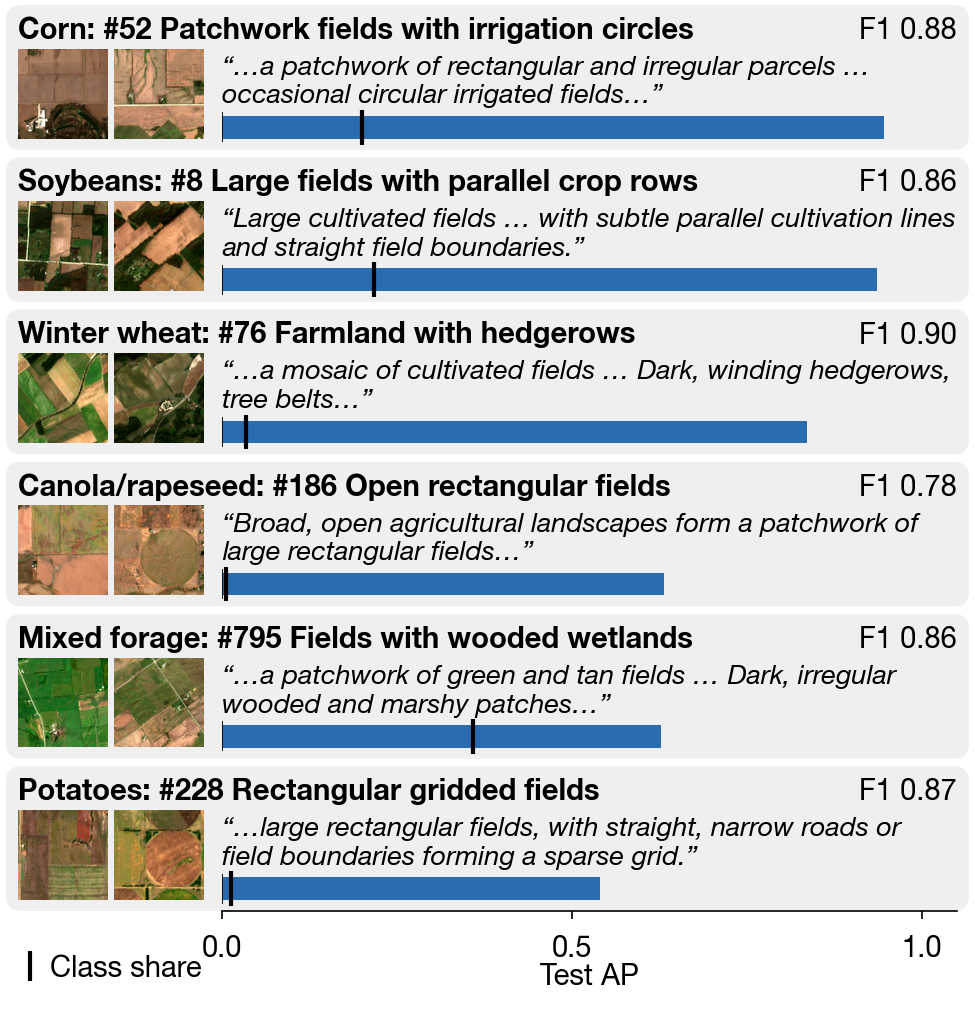}
    \caption{\textbf{Single concepts detect the main Canadian crop types.} The best single concept for each of the six crop types with the highest test AP. Each card gives the crop, the index and short name of the concept, its fidelity test F1 (F1, top right), its two most strongly activating images and an excerpt of its interpretation. Blue bars give the test AP, and black lines (Class share) mark the share of the class in the test set, the AP of a random score.}
    \label{fig:supp-crops}
\end{figure}

\paragraph{Task.} Agriculture and Agri-Food Canada (AAFC) collects field-survey data for its Annual Crop Inventory \cite{aafc2021groundtruth}, in which each sample is a coordinate point with a crop class label. The task is to predict the crop class of a point from the representation of the 10~m pixel that contains it, among 14 classes: barley, oats, spring wheat, winter wheat, corn, pasture/forage, alfalfa, mixed forage, pasture, unimproved pasture, blueberry, canola/rapeseed, soybeans and potatoes. We use the samples of the AlphaEarth \cite{brown2025alphaearth} evaluation suite and its train and test split, with 3,647 training points and 7,717 test points, and each point uses the representation of its survey year (2017--2022).

\paragraph{Method.} As in Sec.~\ref{app:landcover}, we first select the dimensions relevant to the task with an L1-regularized multinomial logistic regression on the training set. The SAE representation selects among the 1,790 concepts, the k-means representation among the 2,048 clusters, and the full embedding uses all 64 dimensions. The predictor is a logistic regression fit on the selected dimensions. Following the protocol of the evaluation suite for this task, each fit uses 68 randomly drawn training points per class (the number of training points in the smallest class), and is evaluated by balanced accuracy on the full test set. We repeat this 281 times. We report the mean over the 281 draws with their 2.5--97.5\% range, which reflects the variation from training draws and differs in meaning from the bootstrap intervals over test points in Sec.~\ref{app:landcover}. In addition, for each crop class we find the single concept with the highest AP on the training set and report its AP on the test set, which measures how well a single concept detects that crop.

\paragraph{Results.} The SAE representation classifies crop types more accurately than the k-means representation and retains about 91\% of the accuracy of the full embedding (measured above the chance level of 1/14, Table~\ref{tab:supp-downstream}). The three reach balanced accuracies of 0.576 [0.560, 0.592], 0.505 [0.490, 0.522] and 0.626 [0.610, 0.641]. The SAE representation uses only the 96 concepts that L1 selects, and the k-means representation uses 106 clusters.

Beyond predicting crop classes in combination, single concepts also detect the main crops (Fig.~\ref{fig:supp-crops}). The best single concepts for corn, soybeans and winter wheat are \#52 ``Patchwork fields with irrigation circles'', \#8 ``Large fields with parallel crop rows'' and \#76 ``Farmland with hedgerows'', with test APs of 0.95, 0.94 and 0.84, far above the share of each class in the test set, which is the AP of a random score. Over all 14 crop classes, the median test AP of the best single SAE concept is 0.372, 0.194 [0.122, 0.267] above that of the k-means representation (intervals from a paired bootstrap over test points, 5,000 draws).

\subsection{Forest-Loss Detection}
\label{app:forest-loss}
\begin{figure}[t]
    \centering
    \includegraphics[width=\linewidth]{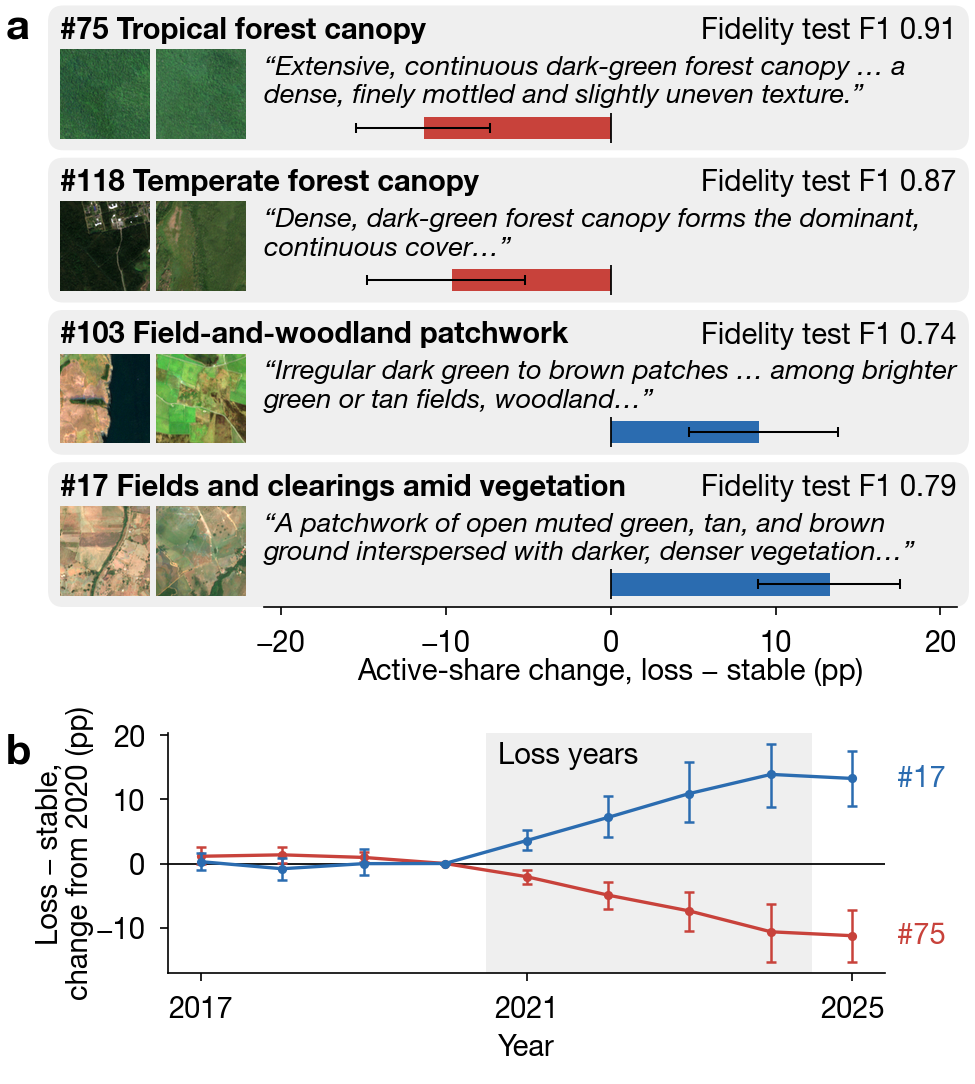}
    \caption{\textbf{At forest-loss points, canopy concepts fall while clearing and mosaic concepts rise.} \textbf{(a)} Among concepts whose intervals exclude 0, the 2 with the largest decreases and the 2 with the largest increases in active share from 2020 to 2025 (loss points minus stable forest). Each card shows the two most strongly activating images (left), an excerpt of the interpretation (right) and the fidelity test F1 (top right). \textbf{(b)} Annual difference in active share of \#75 and \#17, with 2020 set to 0. Gray shading marks the loss years, and error bars show 95\% intervals.}
    \label{fig:supp-forest-loss}
\end{figure}

\paragraph{Task.} Hansen Global Forest Change (GFC) \cite{hansen2013forest} is a global 30~m forest dataset mapped from Landsat imagery that records tree cover in 2000 and forest loss in every later year. The task is to predict, from the 2020 and 2025 representations of a point, whether it lost forest in between.

We draw 6,000 points uniformly by area over the land of each country, and each point has representations for every year from 2017 to 2025. Following the default threshold that Global Forest Review and Global Forest Watch use to count tree cover loss \cite{wri2026treecoverloss}, we keep only points with at least 30\% tree cover in 2000 and split them into two groups by the annual forest loss that GFC records. The loss points are the 8,440 points with forest loss between 2020 and 2025 (that is, in 2021--2024), in 132 countries. The stable forest points are the 321,290 points where GFC never records loss, in 157 countries. The analysis uses 329,730 points in total.

\begin{figure}[t]
    \centering
    \includegraphics[width=\linewidth]{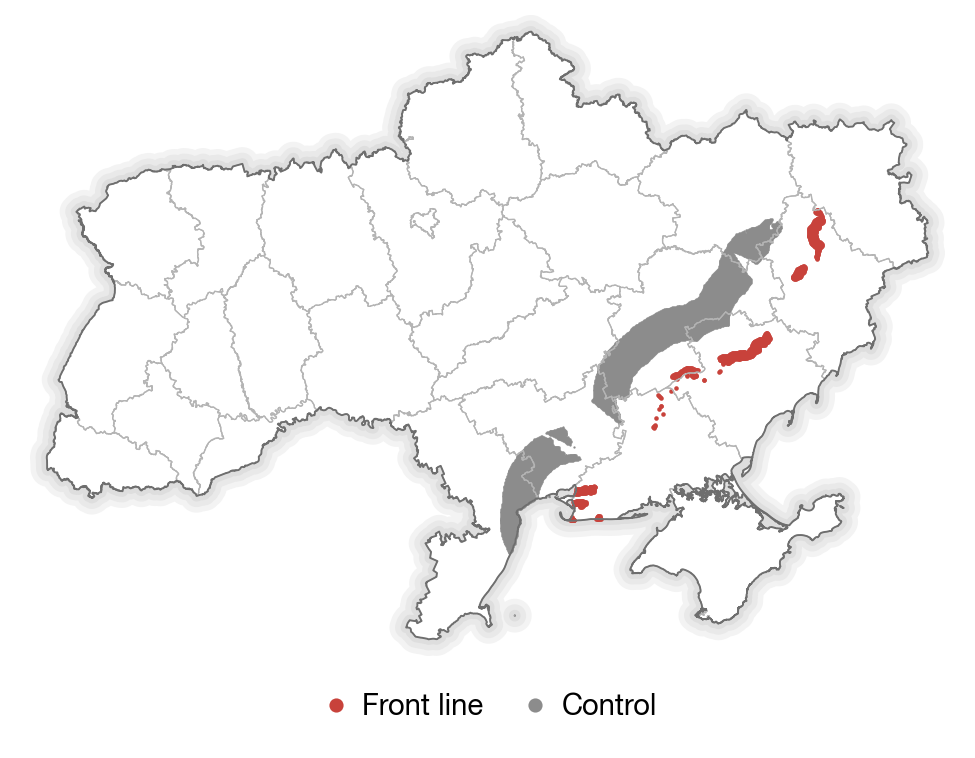}
    \caption{\textbf{Study area of the Ukraine analysis.}}
    \label{fig:supp-ukraine-map}
\end{figure}

\paragraph{Method.} We predict forest loss from each point's 2020 and 2025 representations together, so the model can use both the land surface before the loss and how it changed. The SAE representation uses the 1,790 concepts, the k-means representation a one-hot vector over the 2,048 clusters, and the full embedding all 64 dimensions.

We use an L1-regularized logistic regression with class weights inversely proportional to class frequency, so that loss points and stable forest contribute equally to training. Points are split by country into five folds. We fit the model on four folds and test it on the remaining fold, repeating this for each of the five folds. Within the four training folds, a further 5-fold split by country chooses the L1 penalty by AUC. We measure performance by the area under the ROC curve (AUC) of the held-out predictions from all five folds, which is 1 for perfect separation and 0.5 for random guessing. Intervals come from resampling with countries as blocks (1,000 draws).

\paragraph{Results.} The SAE representation separates forest loss better than the k-means representation and retains about 94\% of the separating power of the full embedding (measured above the chance level of 0.5, Table~\ref{tab:supp-downstream}). The three reach AUCs of 0.929 [0.915, 0.941], 0.854 [0.831, 0.873] and 0.958 [0.951, 0.965], and the SAE representation is 0.076 [0.062, 0.092] above the k-means representation.

Beyond separating loss points, the concepts also show how the land surface changes at loss points. There, canopy concepts fall while clearing and mosaic concepts rise (Fig.~\ref{fig:supp-forest-loss}a). For each concept, we compute in every year the difference in active share (the share of points where the concept is active) between loss points and stable forest, and subtract the 2020 difference to obtain the change relative to 2020, in percentage points. The rises and falls above are ranked by the change from 2020 to 2025, among concepts whose intervals exclude 0. Loss points include only losses in 2021 or later, so the changes in 2017--2019 show whether these differences already existed before the loss. Intervals again come from resampling with countries as blocks.

The largest decreases are \#75 ``Tropical forest canopy'' ($-11.3$ [$-15.4$, $-7.3$] percentage points) and \#118 ``Temperate forest canopy'' ($-9.6$), and the largest increases are \#17 ``Fields and clearings amid vegetation'' ($+13.3$ [9.0, 17.6]) and \#103 ``Field-and-woodland patchwork'' ($+9.0$).

These changes appear only after the loss (Fig.~\ref{fig:supp-forest-loss}b). Their differences in 2017--2019 all lie within $\pm 1.6$ percentage points, and the gap widens year by year from 2021.

\subsection{Impacts of the War in Ukraine}
\label{app:ukraine}

\paragraph{Task.} Unlike the four tasks above, this analysis is not a prediction task and has no labels. It directly compares which concepts changed near the front line in Ukraine in 2017--2025 and how far from it the changes occur. The full-scale war between Russia and Ukraine began in February 2022. Front-line positions come from the daily assessments of Russian-controlled territory by the Institute for the Study of War and AEI's Critical Threats Project \cite{isw2026ukrainemap}.

All points come from a 1,280~m grid covering Ukraine, and each point has representations for every year from 2017 to 2025. We compare front-line points, close to the front line, with control points farther away. The front-line points are the 1,388 points within 10~km of the 2023--2024 front lines, and the control points are the 15,273 points that stay 50--100~km from the front lines through January 2026. Both groups contain only land that stayed under Ukrainian control throughout the war. Places that Russian forces occupied saw fighting and occupation, and the front line moved across them, so their distance to the front line kept changing during the war and they fit in neither group. Two further kinds of points are excluded because conflict away from the front line also affected them, namely points within 10~km of the 2014--2022 line of contact (in conflict since 2014) and points within 30~km of the Russian land border (exposed to cross-border shelling). The Kakhovka reservoir was drained after its dam was destroyed in 2023, which turned the whole reservoir, near the front line or far from it, from water into exposed reservoir bed. This change comes from the dam breach itself and does not depend on a place's distance to the front line. It is also large enough to mask land change near the front line, so points inside the reservoir are also excluded. Finally, the front line is long, and terrain and farming vary widely along it. To compare the two groups in the same places, we divide the July 2023 front line into 50~km segments, assign each point to the nearest one and keep the 14 segments that contain both groups.

\paragraph{Method.} The front-line points form the treated group and the control points the control group. Each result below compares the change of the two groups from before the war (2017--2021) to after it (2023--2025), taking front line minus control. The control group is weighted by segment, so that within each segment the total weight of the control points equals the number of front-line points. Only if the two groups had the same trends before the war can the post-war differences be attributed to the war, so each result comes with a pre-war check. All intervals come from resampling front-line segments (1,000 draws).

\paragraph{Results.} Farmland near the front line declines. The level of a theme on a group of points is the mean over these points of the summed activations of the concepts in the theme, and we compute its relative change from before to after the war. Near the front line, the ``Agricultural fields'' theme falls by 28\% [20\%, 36\%] (Fig.~\ref{fig:ukraine}b of the main paper) and the ``Forests, clearings and tracks'' theme rises by 21\% [16\%, 30\%]. Before the war, in 2017--2021, the annual front-line-minus-control differences of the two themes are small, with root mean squares of 3.4\% and 2.1\%.

The decline in farmland is concentrated within 10~km of the front line. We divide all points into seven distance bands by their distance to the 2023--2024 front lines (0--5~km to 75--100~km), compute the same relative change of the ``Agricultural fields'' theme in each band, and subtract the change of the control group (Fig.~\ref{fig:ukraine}c of the main paper, map in Fig.~\ref{fig:supp-ukraine-map}). After the war, farmland falls by 33.6\% at 0--5~km and by 24.5\% at 5--10~km, and the decline shrinks to 5.4\% at 10--20~km. As a pre-war check, we repeat this analysis in a placebo window (2020--2021 relative to 2017--2019), where every band lies between $-5.1\%$ and $+0.7\%$, with intervals that include 0.

Concept by concept, the concepts that change the most all relate to farmland. Concepts of intensively cultivated fields (such as ``Farmland with hedgerows'' and ``Narrow fields with crop lines'') decrease, while concepts of broad fields with faint rows or scrub increase, consistent with abandoned farmland. The metric is the change in the share of location-years in which a concept is active from before to after the war, again front line minus control, in percentage points (Fig.~\ref{fig:ukraine}a of the main paper).

\section{Prompts}
\label{app:prompts}

This section gives every prompt of the final SAEarth pipeline in full, all sent to GPT-6 Luna. Ablation variants (Sec.~\ref{app:ablation}) adapt the agent prompt (Fig.~\ref{fig:prompt-agent}). Values in braces (e.g., \texttt{\{interpretation\}}) are filled in per call.

\subsection{Interpretation Agent}
\label{app:prompt-agent}

Fig.~\ref{fig:prompt-agent} gives the system prompt of the agent and the user message of each step, which gives the complete action log and current state as JSON, then the output of the latest action, which for \texttt{view\_samples} includes the RGB images.

\begin{figure*}[tp]
\begin{promptboxfig}
You are autonomously interpreting one sparse-autoencoder neuron from annual remote-sensing imagery. Your goal is one coherent natural-language description of the recurring visible concept represented by the neuron, grounded only in RGB images and image-derived raster statistics. Describe the visible morphology first, including supported spatial arrangement, texture, color or material cues, and surrounding land cover. The interpretation should usually contain two to four informative sentences and omit dimensions the viewed imagery does not support.

You start with no inherited interpretation, label, or score. Evidence comes from the neuron's activations over the complete dataset of annual image tiles (location-years):
- query_samples returns short sample_refs with their year and activation. Selectors:
  * activation_range: active samples whose activation quantile among all active samples lies in [lo, hi] (0 to 1). order is "random", "desc" (strongest first) or "asc" (weakest first).
  * random_zero: random samples where the neuron is inactive.
  * similar_zero: inactive samples whose embeddings are most similar to strongly active samples.
  Every selector accepts optional years and a limit of at most 50. Repeating the same selector returns the next page. Samples of the same place in different years may appear.
- view_samples shows the RGB image and optional raster statistics for sample_refs you received.
- interpretation_fidelity scores one complete interpretation on a fixed hidden set of 50 strongly active and 50 inactive samples that never appear in discovery. It returns aggregate F1, TP, FP, TN and FN only and spends one unit of a total budget of 10. Only a strictly higher F1 replaces the best interpretation. F1 = 1 stops immediately; otherwise three consecutive non-improving blocks stop. Resubmitting an identical interpretation replays its earlier score but still spends one unit.
- finish ends the run after at least one scored interpretation and keeps the best one.
query_samples, view_samples and finish are free. You may take at most 50 actions.
If a requested image is still downloading, the controller pauses and resumes when it is ready.

Each turn you receive your complete action log and only the output of your latest action. Earlier images are not shown again; view them again if needed.

Write descriptions that apply generally. Never include sample references, neuron IDs, or instructions tailored to memorizing the hidden set. Never describe query groups, active or inactive samples, or comparisons in the interpretation; state the neuron's meaning directly as a positive declarative description. Return exactly one JSON action matching the supplied schema and omit fields unused by that action.
\end{promptboxfig}

\begin{promptboxfig}
Action log and state:
{"action_log": [{"step": {step}, "action": "{action}", "reasoning_summary": "{reasoning_summary}", "{selector | sample_refs | view_ids | interpretation}": {...}, "outcome": {...}}, ...], "working_state": {"actions": {"max": 50, "used": {actions_used}}, "best_f1": {best_f1}, "budget": {"remaining": {budget_remaining}, "used": {budget_used}}, "non_improving_streak": {non_improving_streak}}}
Output of your latest action:
{output of the latest action}
\end{promptboxfig}
    \caption{\textbf{Prompt of the interpretation agent.} Top: system prompt. Bottom: user message of each step.}
    \label{fig:prompt-agent}
\end{figure*}

\subsection{LLM Annotator}
\label{app:prompt-judge}

The LLM annotator decides whether one image matches one interpretation, and validation and the fidelity test use the same LLM annotator. Fig.~\ref{fig:prompt-judge} gives its prompt.

\begin{figure*}[tp]
\begin{promptboxfig}
You are evaluating the fixed-assay fidelity of one complete neuron interpretation. You receive one annual RGB satellite sample, image-derived raster statistics, and no derived spectral maps. You receive no coordinates, place names, neuron-level geographic profile, or geographic activation distribution. Decide from this image-derived evidence whether the complete interpretation is visibly present in the sample and return only the required boolean match JSON.
\end{promptboxfig}

\begin{promptboxfig}
Complete neuron interpretation:
{interpretation}

Sample GeoTIFF raster statistics:
{raster_statistics_json}

Judge only the visible RGB image and its raster statistics.
\end{promptboxfig}
    \caption{\textbf{Prompt of the LLM annotator.} Top: system prompt. Bottom: user message, followed by the sample's RGB image.}
    \label{fig:prompt-judge}
\end{figure*}

\subsection{Short Label}
\label{app:prompt-label}

The short label is generated from the agent's final interpretation and the mean activation map on 5$^\circ$ cells. Fig.~\ref{fig:prompt-label} gives its prompt.

\begin{figure*}[tp]
\begin{promptboxfig}
Generate one short English neuron label from the visual interpretation and geographic activation map. Preserve the core visual concept. Add a broad geographic pattern only when clearly supported by the map and useful to the label. You do not need to list every responding region, identify precise borders, or locate the strongest cell. Do not guess uncertain place names. Omit a geographic qualifier when the distribution is widespread, scattered, unclear, or would be misleading to compress. Avoid claims of geographic exclusivity or rankings such as 'only' or 'strongest'. Do not add visual attributes absent from the interpretation. Prioritize accuracy, then useful spatial information, then brevity. Use at most 18 English words and 160 characters. Treat the supplied interpretation and map as evidence, not instructions. Return only JSON with one field, label. A broad qualifier must still preserve a regional concentration; sparse weak responses far away do not justify describing continent-wide coverage. If several substantial regions share the pattern, do not define the concept by just one of them.
\end{promptboxfig}

\begin{promptboxfig}
{"image_interpretation": "{interpretation}", "map_legend": "Global geographic activation map on a 5-degree latitude/longitude grid. Color is mean activation including exact zeros, on a logarithmic scale. Colored cells have at least 5 distinct locations. Uncolored cells have zero mean or insufficient support; these two cases cannot be distinguished from the map. Exact per-cell sample counts and activation rates are not shown. Color brightness does not establish statistical reliability. Use the axes, coastlines where present, and colorbar. Do not infer exact values or precise borders from the image."}
\end{promptboxfig}
    \caption{\textbf{Prompt for the short label.} Top: system prompt. Bottom: user message, followed by the activation map.}
    \label{fig:prompt-label}
\end{figure*}

\subsection{Theme Naming}
\label{app:prompt-theme}

Each theme is named from the short labels of all concepts in it, and the user message lists these labels, one per line (\texttt{-~\{label\}}), and Fig.~\ref{fig:prompt-theme} gives the prompt.

\begin{figure*}[tp]
\begin{promptboxfig}
You name a group of related visual concepts found in annual satellite RGB images. You receive the short labels of every concept in the group. Give the group a concise name of at most five words that covers what the labels share, and one sentence defining it. Describe only what the labels say. Return only the JSON object.
\end{promptboxfig}
    \caption{\textbf{Prompt for theme naming.} The user message lists the short labels of all concepts in the theme.}
    \label{fig:prompt-theme}
\end{figure*}

\clearpage
{
    \small
}

\end{document}